\pdfoutput=1

\documentclass{article}
\usepackage{iclr2027_conference,times}

\iclrfinalcopy

\usepackage{amsmath,amsfonts,bm}

\def\1{\bm{1}}

\DeclareMathAlphabet{\mathsfit}{\encodingdefault}{\sfdefault}{m}{sl}
\SetMathAlphabet{\mathsfit}{bold}{\encodingdefault}{\sfdefault}{bx}{n}

\usepackage{amsmath}
\usepackage{amssymb}
\usepackage{amsthm}
\newtheorem{proposition}{Proposition}
\usepackage{booktabs}
\usepackage{array}
\usepackage[most]{tcolorbox}
\usepackage{listings}
\usepackage{graphicx}
\usepackage{wrapfig}
\usepackage{needspace}

\usepackage{placeins}
\usepackage{hyperref}
\usepackage{url}
\hypersetup{colorlinks=true,linkcolor=black,citecolor=black,urlcolor=black}

\newcommand{\blue}[1]{{\color{black}{#1}}}

\title{Drifting and Merging:\\The Dynamics of LLM Degeneration}
\author{Xin Du$^{1,*}$, Shan Yin$^{2}$ \& Bin He$^{1}$ \\
{\small $^{1}$Shanghai Research Institute for Intelligent Autonomous Systems, Tongji University} \\
{\small $^{2}$University of Electronic Science and Technology of China} \\
\small\texttt{\{duxin,hebin\}@tongji.edu.cn, yins@std.uestc.edu.cn}}

\newcommand{\tcollapse}{t_{\mathrm{collapse}}}
\newcommand{\taudrift}{\tau_{\mathrm{drift}}}
\newcommand{\taumerge}{\tau_{\mathrm{merge}}}
\newcommand{\ploss}{\mathcal{L}_{\mathrm{prompt}}}
\newcommand{\Rresp}{R_{\mathrm{pert}}}

\begin{document}
\maketitle
\lhead{Published as a conference paper at ICLR 2027}
\begingroup
  \makeatletter
  \renewcommand{\@makefntext}[1]{\noindent#1}
  \makeatother
  \footnotetext{$^{*}$Corresponding author.}
\endgroup

\begin{abstract}

An LLM can continue generating long after its output has stopped making
meaningful progress. What determines whether generation continues to develop the
text or becomes generic, incoherent, or repetitive? Since
\citet{holtzman2020curious}, much research has focused on decoding and
fine-tuning methods to reduce these problems, but how they develop during
generation remains poorly understood. We organize these forms of text
degeneration through two autoregressive effects: \emph{drifting} moves the
distribution of generated text away from the natural-language distribution,
while \emph{merging} makes predictions from different histories increasingly
similar. To test this framework quantitatively, we focus on persistent
repetition, whose onset is relatively easy to identify. We call this onset time
the \emph{collapse time}. We define and measure drifting and merging times,
$\taudrift$ and $\taumerge$, from prompts alone and use them to predict collapse
time. Across 16 models, five corpora, and five attention temperatures, a
regression using these two timescales explains 93.8\% of the variance in mean
log collapse time on the fitting data. Guided by this analysis, we propose a
simple fine-tuning objective that increases $\taumerge$. This increases
Llama-3.1-8B's geometric-mean collapse time to $5.52\times$ its original value
with zero additional data.

\end{abstract}

\section{Introduction}
\label{sec:introduction}

Coding, reasoning, and agent workflows can now involve tens or hundreds of
thousands of generated tokens, often across multiple model calls. Across these
long sequences, outputs must do more than read fluently in isolation: they must
remain consistent with earlier requirements and decisions. As generation
continues, it can lose this consistency, become generic or incoherent, or get
stuck in a repetitive loop. These forms of \emph{neural text degeneration}
\citep{holtzman2020curious} make it difficult to sustain reliable generation
over long tasks. Existing methods address degeneration by modifying decoding,
training objectives, or data preparation
\citep{meister2023locally,welleck2020unlikelihood,xu2022breakloop,li2023repetition}.
Recent work also improves long-form generation through decoding interventions
\citep{he2026stable} and training that interleaves planning, writing, and
reflection \citep{sun2026iscot}.
To study the dynamics behind these failures, we focus on uninterrupted text
generation: what changes as the model repeatedly conditions on its own outputs,
and how do those changes affect long-term stability?

\begin{figure}[t]
    \centering

    \includegraphics[width=\linewidth]{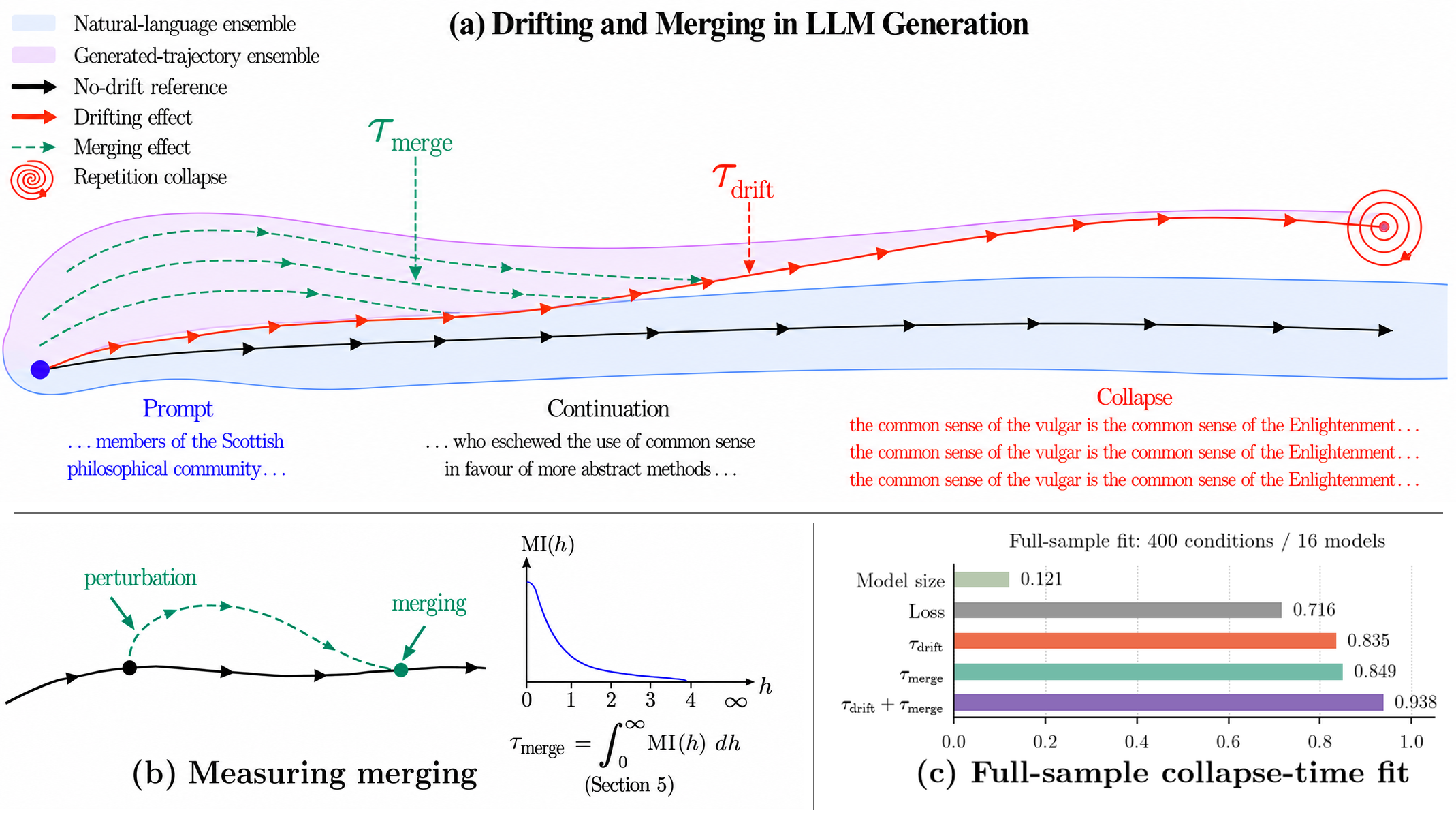}
    \caption{Drifting, merging, and collapse in autoregressive generation.
    \textbf{(a)} Proposed mechanism and an example of repetitive collapse.
    \textbf{(b)} Merging measured by entropy-normalized mutual-information decay
    after a token perturbation.
    \textbf{(c)} Full-sample $R^2$ for predicting mean log collapse time across
    400 conditions; the joint predictor labeled $\taudrift+\taumerge$ gives
    $R^2=0.938$. Labels name the timescales; drifting enters the regression
    logarithmically and merging linearly.}
    \label{fig:prediction}
\end{figure}

A natural starting point is predictive (cross-entropy) loss, which measures how
well a model predicts the next token in corpus text. During generation, each
generated token becomes part of the history used for later predictions.
Understanding degeneration therefore requires examining how the
generation process evolves as the model repeatedly extends its own history.
As generation continues, the distribution of generated text can drift away
from the natural-language distribution. We call this process \emph{drifting}.

Drifting, however, does not describe whether different histories
remain predictively distinguishable. To examine how these distinctions evolve,
we consider a text ensemble generated from different natural-language histories,
rather than a single trajectory. We call the fading of predictive distinctions
within this ensemble \emph{merging}: predictions from different histories become
increasingly similar, weakening the histories' influence on what comes next,
even when the output remains fluent. Geometrically, merging can be viewed as a
contraction of the ensemble's effective ``volume'' in predictive-state space, as
illustrated in Figure~\ref{fig:prediction}(a). In
Section~\ref{sec:drifting-merging-model}, we show how drifting and merging in a
toy ODE can produce patterns similar to different forms of text degeneration.

To test this framework quantitatively, we focus on \emph{repetitive collapse}, a
particularly conspicuous form of degeneration in which generated text becomes
trapped in a loop of repeated words or phrases. Its identifiable onset makes it
well suited for connecting the two effects to an observable outcome. We define
the \emph{collapse time} as the generated-token position at which that loop
begins (Section~\ref{sec:collapse-time}). Our target is modeling of the
geometric-mean collapse time across prompts for each model, corpus, and
generation setting.

We characterize the two effects through a drifting time $\taudrift$ and a
merging time $\taumerge$: longer times indicate slower drifting from natural
language and longer retention of distinctions between histories, respectively.
Both are estimated from prompts, without generating the long continuations whose
collapse times we seek to predict. We estimate $\taudrift$ from the predictive
loss in the prompts. To estimate $\taumerge$, we perturb a token in the prompts
and measure how long its effect on predictions persists along subsequent tokens
in the original prompt, as illustrated in Figure~\ref{fig:prediction}(b).

The two timescales represent two sources of constraints that prevent repetition
collapse: the constraint from natural-language structure and the constraint from
the evolving context. A generation enters repetition loop if both constraints
are lost, producing non-language and generic text. Losing either alone need not
produce a loop: text can become incoherent without repeating, or remain fluent
but generic. We model persistent repetition as arising when both constraints
weaken, and relate their timescales to collapse time in
Section~\ref{sec:escape-relation}.

We test this prediction across 16 models, five corpora, and five attention
temperatures (i.e., 400 conditions). Attention temperature controls the
sharpness of attention weights and defaults to 1.0. Measurements suggest that
longer $\taudrift$ and $\taumerge$ are strongly associated with later collapse.
As shown in Figure~\ref{fig:prediction}(c), a simple regression using
$\log\taudrift$ and $\taumerge$ explains 93.8\% of the variance in mean log
collapse time across the 400 conditions used for fitting.

Results of held-out experiments across attention temperatures and model sizes
(Section~\ref{sec:results}) support the complementary roles of drifting and
merging. First, moderately lowering attention temperature can delay collapse
even while increasing prompt loss (i.e., shorter $\taudrift$), a pattern that
drifting alone does not explain. Second, LongWriter models
\citep{bai2025longwriter}, post-trained for long-form generation, collapse later
than their base models despite higher prompt loss under raw continuation. In
both settings, longer merging times $\taumerge$ help account for the delayed
collapse.

These results motivate a new LLM fine-tuning objective: increasing $\taumerge$
through training to preserve predictive distinctions between histories for
longer and delay repetitive collapse. We fine-tune Qwen3-4B and Llama-3.1-8B
with this objective while limiting increases in prompt loss and deviation from
the base model. Without additional training data, fine-tuning extends
Llama-3.1-8B's geometric-mean collapse time by up to $5.52\times$, with little
change in prompt loss. Under greedy decoding, the fine-tuned 8B model collapses
later than an unmodified 300B model (Section~\ref{sec:taupert-finetuning}).
These results suggest that information persistence offers a promising new
direction for shaping the long-term behavior of LLM generation while maintaining
predictive quality.

\section{Related Work}
\label{sec:related}

\paragraph{Neural text degeneration and repetition.} Prior work has proposed
several explanations for why generated text degenerates or enters repetition
loops. \citet{holtzman2020curious} reveals that greedy and beam decoding can
produce repetition even when a model assigns high likelihood to natural-language
data. Repetition can also take the form of recurring code structures rather than
exact token loops \citep{dong2025repetition}. Proposed explanations include
transitions that concentrate probability on the same tokens
\citep{fu2021theoretical}, repetition that reinforces itself
\citep{xu2022breakloop}, and repeated training material
\citep{li2023repetition}. Repeated-subsequence statistics also show differences
in the long-range structure of generated and natural text
\citep{tanakaishii2026repeated}. We study how drifting and merging jointly
predict repetitive collapse time and test whether increasing information
persistence delays collapse.

\paragraph{Long-horizon generation and interventions.}
Research on long-horizon generation has proposed practical methods for
sustaining long-form output \citep{bai2025longwriter}.
During generation, a model must repeatedly use its own outputs as context. Exposure-bias studies examine this
shift from reference to model-generated histories \citep{arora2022exposure}
and whether models recover from earlier deviations \citep{he2021selfrecovery}.
Practical methods include unlikelihood training \citep{welleck2020unlikelihood},
probability truncation \citep{holtzman2020curious}, long-output fine-tuning
\citep{bai2025longwriter}, and explicit planning \citep{yang2023doc}.
Recent methods combine planning with feedback for constrained long-form
output \citep{zhu2026hiflow}, or train models to interleave planning, writing,
and reflection \citep{sun2026iscot}. Other work studies output-length
instability through attention traces and decoding interventions
\citep{he2026stable}. We focus on the underlying dynamics of text generation:
how stability changes as a model continues to generate under a fixed decoding
rule.

\paragraph{Dynamics and information persistence.}
Dynamical studies and memory measures provide tools for studying how generation
changes over time. Prior work examines temperature-dependent transitions and
dimensional collapse in generated text \citep{nakaishi2024phase,du2025correlation}.
Recent work links mode collapse to internal trajectories becoming confined to
a low-dimensional space and reduces it by regulating the value cache
\citep{du2026geometric}. Lagged token mutual information measures dependence between observed tokens
\citep{lin2017critical}, while Fisher memory and information response measure
how perturbations affect later states \citep{ganguli2008memory,auconi2021response}.
We use token perturbations to measure how long predictive differences between
histories persist. Combining this local measure of merging with drifting lets
us predict repetitive collapse time from prompts. Appendix~\ref{app:related}
provides an extended review and compares information-persistence measures.

\section{A Dynamical View of LLM Degeneration}
\label{sec:drifting-merging-model}

\begin{figure}[!t]
    \centering
    \vskip -1em
    \includegraphics[width=\linewidth]{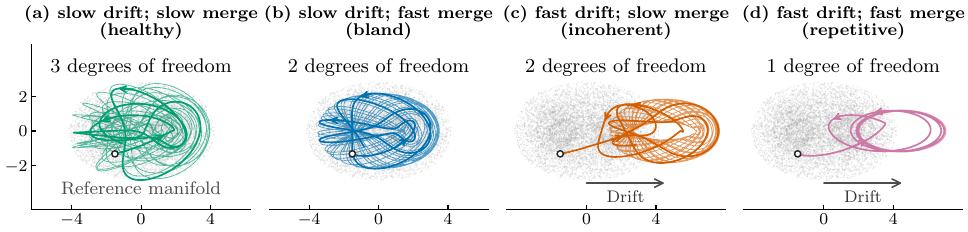}
    \caption{Drifting and merging remove different sources of variation
    in a dynamical toy model; together they make motion approach a periodic loop.
    Gray points sample the reference distribution, and each colored curve
    follows one trajectory from a shared initial state (open circle).
    Thicker segments highlight early motion, with arrows along the curves
    indicating forward time.}
    \vskip -1em
    \label{fig:drifting-merging-regimes}
    \label{fig:toy-displacement-regimes}
\end{figure}

Prior work has explained repetitive degeneration through the tendency of
probability self-reinforcement in LLMs: as a pattern repeats in the context, a
language model can assign higher probability to repeating it again
\citep{xu2022breakloop}. However, explaining how repetition reinforces itself
does not by itself explain how generation first becomes trapped in a repetitive
loop. We approach this question through the long-term dynamics of generation.
Rather than tracking only the probabilities of repeated patterns, we study how
an ensemble of predictive states evolves, focusing on drifting and merging. A
simple dynamical system lets us examine how these two processes separately and
jointly change long-term behavior.

We use a Stuart--Landau-type toy ODE with three oscillatory components to
demonstrate the core idea. One component persists throughout. Of the other two,
one decays as the state drifts away from a reference manifold; the other decays
under strong merging, which contracts differences between initial states in that
component. Figure~\ref{fig:drifting-merging-regimes} compares four settings of
the drifting and merging controls, with the same equations, initial state, and
reference distribution. Figure~\ref{fig:drifting-merging-regimes}(a) shows the
case without drifting and with weak merging, in which three independent
frequencies survive. In (b), strong merging alone leaves two frequencies near
the reference manifold; in (c), drifting alone also leaves two, but the state
drifts away from the manifold. Both retain nonperiodic motion, despite losing
different oscillatory components. When drifting and strong merging act together,
only one frequency survives and motion approaches a periodic loop (d).
Appendix~\ref{app:drift-merge-toy} provides the equations and more analysis.

These regimes offer an analogy for blandness, incoherence, and repetition in
text generation \citep{holtzman2020curious}. Merging reduces predictive
distinctions between histories, diminishing context-dependent variation. Text
can then remain fluent yet become generic and less relevant to its context,
suggesting a connection to blandness. Drifting, by contrast, moves generation
away from natural-language structure, weakening the constraints that support
semantic coherence. Text may then continue to vary without remaining coherent.
The periodic motion under their combined action provides an analogy for
repetition. Appendix~\ref{app:qualitative-regimes} illustrates these behaviors
in generated text. For text generation, blandness and incoherence need not be
final outcomes: they may be intermediate stages as further drifting or merging
leads toward repetition.

We next study how the rates of drifting and merging relate to the onset of
degeneration. Blandness and incoherence often develop gradually, without a
clear onset. We therefore focus on repetitive collapse, whose onset is easier
to identify. The next section defines collapse time and prompt-based measures
of drifting and merging.

\section{Measuring Collapse, Drifting, and Merging}
\label{sec:measurements}

\subsection{Collapse time}
\label{sec:collapse-time}

For quantitative analysis, we focus on collapse time---the onset of repetitive
collapse---under greedy decoding. This strategy selects the most likely token
at each step. Early studies found it prone to repetition
\citep{holtzman2020curious}, yet it is increasingly used in reasoning tasks.
We use greedy decoding throughout the primary experiments to remove
token-sampling randomness and isolate variation in collapse time across
initial histories. Non-greedy decoding does not necessarily prevent
degeneration, and we also observe similar trends under token sampling.

We define collapse time as the generated-token position at which persistent
repetition begins, using a sliding-window version of the REP-4 metric
\citep{welleck2020unlikelihood} to locate its onset. Our target is the behavior
of a trajectory ensemble generated from the same LLM, not the exact
collapse time of an individual rollout. For each model and generation setting,
we therefore summarize collapse times over a given set of prompts by their
mean in log time, corresponding to the geometric mean in token units:
\begin{equation}
    y=\frac{1}{N}\sum_{i=1}^{N}\log t_{\mathrm{collapse}}^{(i)},
    \quad
    t_{\mathrm{collapse}}^{(i)}=\operatorname{Onset}\!\left[\operatorname{REP}_{4}^{(i)}\right],
    \quad
    \operatorname{REP}_{4}^{(i)}(t;W)=\sum_{u=t-W+1}^{t} \frac{z_{i,u}}{W}.
    \label{eq:target}
\end{equation}
Here $y$ is the mean log collapse time over $N$ prompts, and
$t_{\mathrm{collapse}}^{(i)}$ is the collapse time of the rollout from prompt
$i$. Because we used greedy decoding, only one rollout is generated per prompt.
The rolling repeated 4-gram score REP-4 averages over $W=64$ positions, with
$z_{i,u}=1$ if the 4-gram ending at position $u$ has appeared earlier in the
generated text, and zero otherwise; prompt tokens are excluded.
Appendix~\ref{app:collapse} specifies the confirmation and onset-localization
procedure; rollouts without confirmed repetition are assigned the generation
horizon.

\subsection{Drifting time from predictive loss}
\label{sec:drifting}

We use prompt loss to construct a timescale $\taudrift$ that characterizes how
quickly generated text drifts from the natural-language distribution. For each
prompt $i$, let $\ell_i$ be the next-token prediction loss on the prompt,
normalized by decoded bytes for comparison across tokenizers
(i.e., in nats per byte). In computing
$\taudrift$, we use only prompt tokens, without generating the long
continuations whose collapse times we seek to predict. Section~\ref{sec:setup}
specifies which prompt tokens are used and how the losses are aggregated for
each model. The connection to drifting comes from the accumulation of excess
loss with text length: a larger excess loss implies a faster decrease in the
relative probability of reference trajectories. Allowing a fitted offset $b_c$
for each prompt corpus $c$, we define the mean excess loss $\Delta\ell_c$ and
its inverse $\taudrift$ for $\ploss>b_c$, as follows:
\begin{equation}
    \ploss=\frac{1}{N}\sum_{i=1}^{N}\ell_i,
    \qquad \Delta\ell_c=\ploss-b_c,
    \qquad \taudrift=\frac{1}{\Delta\ell_c}.
    \label{eq:tau-loss-offset}
\end{equation}
A larger $\taudrift$ indicates slower drifting under this approximation.
The offset $b_c$ is fitted jointly with the collapse-time relation on the
fitting conditions, and provides a proxy for the corpus entropy rate
(see Appendix~\ref{app:loss-accumulation} for clarification).

\subsection{Merging time from information persistence}
\label{sec:merging}
\label{sec:taupert-definition}

Merging describes how predictions from different histories become
less distinguishable over time. We probe this by replacing one prompt token
with model-predicted alternatives and comparing the later predictions
(Figure~\ref{fig:prediction}(b)). Each replacement gives a different history.
We keep all subsequent prompt tokens unchanged, so differences in predictions
reflect the replacement rather than different generated text. Faster convergence
of these predictions indicates faster local merging.

Let $Y_s$ denote the replacement token at position $s$, with probabilities
given by the model. For each replacement, we compute the predictive distribution
of $Y_{s+h}$ at $h$ tokens later ($h=1,2,\ldots$). If these distributions
coincide, the later prediction contains no information about the replacement.
Mutual information measures how much of this information remains. We normalize
it by the initial token entropy and integrate the response to summarize how
long predictive differences persist:
\begin{equation}
    \taumerge\equiv\int_0^\infty \Rresp(h)\,\mathrm{d}h,
    \qquad \Rresp(h)\equiv\mathbb{E}_{x,s}\!\left[
    \frac{I(Y_s;Y_{s+h}\mid x_{<s})}{H(Y_s\mid x_{<s})}
    \right],
    \qquad \Rresp(0)=1.
    \label{eq:tau-pert}
\end{equation}
Here, $x$ is a prompt. The average $\mathbb E_{x,s}$ gives equal weight to
prompts and weights positions within each prompt by their initial token
entropy. The information quantities refer to the replacement procedure above:
the prefix $x_{<s}$ determines the replacement probabilities, and subsequent
prompt tokens remain fixed. The response $\Rresp(h)$ measures the fraction of
information about the replacement remaining after $h$ tokens. Its integral
expresses persistence in token units; for example, an exponential response
$e^{-h/\tau}$ has area $\tau$.

In practice, we use the eight most probable replacement tokens at each sampled
position and renormalize their probabilities. We compute mutual information
through an equivalent formula based on the generalized Jensen--Shannon
divergence of the predictive distributions, weighted by the replacement
probabilities \citep{lin1991divergence}. After normalization and averaging, we
integrate the response over eight token lags using the trapezoidal rule. Below,
$\taumerge$ denotes this finite-horizon measure of local predictive persistence.
Appendix~\ref{app:estimator} gives computation details. The next section relates
the two prompt-based timescales to repetitive collapse time.

\section{Modeling and Predicting Collapse Time}
\label{sec:results}

\label{sec:escape-relation}
\label{sec:regression}

\blue{
We combine drifting and merging in a first-passage model of collapse,
based on the hypothesis that persistent repetition begins when both
natural-language structure and generation history no longer sufficiently
constrain generation.
}

\blue{
Excess loss accumulates with text length, reducing the relative probability
of natural-language continuations. Over an effective interval, we model
the probability of losing natural-language
structure as $p_{\mathrm{language}}
=1-\exp(-\beta_0\{\Delta\ell_c\}^{\beta_{\mathrm{drift}}})$, where
$\Delta\ell_c=1/\taudrift$ is the excess loss defined in
Equation~\eqref{eq:tau-loss-offset}, with $\beta_0,\beta_{\mathrm{drift}}>0$.
For $\beta_0\{\Delta\ell_c\}^{\beta_{\mathrm{drift}}}\ll1$, this probability is approximately
\[
p_{\mathrm{language}} \approx \beta_0\taudrift^{-\beta_{\mathrm{drift}}}.
\]
Historical constraints arise throughout generation, and their persistence
determines how many remain active. We model the mean number of active
constraints as proportional to the integrated information response,
$\int_0^\infty \Rresp(h)\,\mathrm{d}h=\taumerge$.
Assuming a Poisson count with mean $\beta_{\mathrm{merge}}\taumerge$,
where $\beta_{\mathrm{merge}}>0$, the probability that none remains is
\[
p_{\mathrm{history}}=\exp(-\beta_{\mathrm{merge}}\taumerge).
\]
Longer information persistence therefore reduces the probability of
losing all historical constraints.
Assuming the two losses are independent and collapse opportunities occur
at rate $r_0>0$, we model the collapse rate as
$r=r_0\,p_{\mathrm{language}}\,p_{\mathrm{history}}$.
We present more details in Appendix~\ref{app:escape-model}.
}

Approximating collapse as a constant-rate process gives
$\mathbb{E}[\log T]=-\log r+\mathrm{const}$ for continuous
first-passage time $T$. This relation motivates the following model for
the measured mean log collapse time:
\begin{equation}
    y_{m,c,a}=\alpha
    +\beta_{\mathrm{drift}}\log\taudrift^{(m,c,a)}
    +\beta_{\mathrm{merge}}\taumerge^{(m,c,a)}
    +\epsilon_{m,c,a},
    \label{eq:collapse-time-model}
\end{equation}
where $m,c,a$ index language model, corpus, and attention temperature,
$\alpha$ absorbs the constant terms, and $\epsilon_{m,c,a}$ is the residual.
Attention temperature is not an input to the predictor; we test whether
the two timescales capture its effects on collapse time.

\blue{
The logarithmic and linear terms arise from different assumptions.
Drifting controls structure loss through excess loss, producing a
power-law factor in the collapse rate. Merging accumulates the influence
of past constraints; the Poisson model converts this accumulated influence
into an exponential probability. Taking the negative logarithm therefore
gives $\log\taudrift$ but a linear $\taumerge$ term.
}

\subsection{Joint prediction}
\label{sec:setup}
\label{sec:all-condition-prediction}

\paragraph{Experimental setup.}

We evaluate 16 base models on five corpora spanning code, mathematics, law,
philosophy, and literature at $T_{\mathrm{att}}\in\{0.5,0.7,1,1.4,2\}$, for a
total of 400 conditions. Each corpus contains 60 prompts; we thus acquired
24,000 greedy rollouts. Every prompt has approximately 512 tokens: 384 context
tokens and 128 tokens for measuring loss and persistence. From each prompt, we
yield one rollout of up to 3,584 tokens; we average log collapse times over the
prompts in each condition (Appendix~\ref{app:models-corpora}).

Attention temperature changes context use while keeping the greedy decoding
rule fixed: values below one sharpen attention weights, values above one
flatten them, and one recovers standard attention. We use the same temperature
in every head and layer; Appendix~\ref{app:models-corpora} gives the scaling
formula. Mixtral-8$\times$22B (141B parameters) and ERNIE-4.5-300B-A47B are
additional held-out models evaluated only at $T_{\mathrm{att}}=1$,
outside these 400 conditions.

\begin{figure}[!t]
    \centering
    \vskip -2em
    \includegraphics[width=\linewidth]{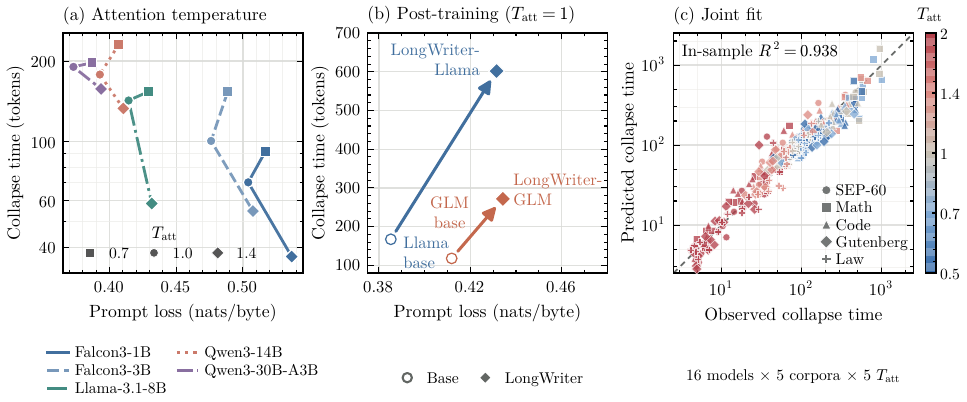}
    \caption{Prompt loss alone misses collapse-time variation captured by the
    joint predictor. Higher loss accompanies later collapse under
    \textbf{(a)} attention-temperature changes on SEP-60 and
    \textbf{(b)} LongWriter post-training at $T_{\mathrm{att}}=1$
    (arrows: base to post-trained).
    \textbf{(c)} Observed versus predicted geometric-mean REP-4 collapse time
    across 400 conditions; the dashed line denotes equality.
    The joint fit achieves in-sample $R^2=0.938$ in mean log time.
    All panels use greedy decoding.}
    \label{fig:phenomenon}
    \label{fig:all-condition-prediction}
\end{figure}

We compare our joint predictor in Equation~\eqref{eq:collapse-time-model} with
four baseline predictors: log total parameter count (including all
mixture-of-experts parameters), byte-normalized prompt loss, $\log\taudrift$,
and $\taumerge$. Corpus offsets and regression coefficients are fitted jointly
on the fitting conditions. Attention temperature is not an input to any
predictor.

\paragraph{Results.}
\label{sec:loss-insufficient}

Prompt loss predicts collapse time better than model size
($R^2=0.716$ versus $0.121$; Figure~\ref{fig:prediction}(c)), but misses
important changes under attention-temperature adjustments and post-training.
Figure~\ref{fig:phenomenon}(a) shows that lowering $T_{\mathrm{att}}$ from
$1$ to $0.7$ delays collapse despite higher loss for all five displayed models
on SEP-60; raising it to $1.4$ produces the opposite pattern.
Figure~\ref{fig:phenomenon}(b) shows a similar contrast: both LongWriter models
\citep{bai2025longwriter} collapse later than their base models despite higher
loss. Thus, lower prompt loss alone does not consistently imply later collapse.

Using $\log\taudrift$, which incorporates fitted corpus offsets, gives
$R^2=0.835$. Adding $\taumerge$ raises this to $0.938$
(Figure~\ref{fig:prediction}(c)). Figure~\ref{fig:all-condition-prediction}(c)
compares the joint predictions with observed collapse times across the 400
conditions, spanning more than two orders of magnitude. These results use
the same conditions for fitting and evaluation. The following held-out tests
examine whether the relation predicts collapse time beyond those conditions;
Appendix~\ref{app:audits} provides fitted offsets and sensitivity checks.

\subsection{Prediction at held-out attention temperatures}
\label{sec:heldout-prediction}

\begin{table}[t]
    \centering
    \vskip -1em
    \caption{Held-out prediction with parameters fitted at $T_{\mathrm{att}}=1$
    and held fixed. \textbf{(a)} Pearson correlation of changes in mean log
    collapse time; the $1.0$ column instead compares in-sample values.
    \textbf{(b)} Signed percentage error in geometric-mean collapse time over
    five corpora; MAE averages absolute percentage errors across models.
    Indented rows omit corpus offsets. Bold and underlining mark the best
    and second-best held-out results.}
    \label{tab:heldout-prediction}

    \begin{minipage}[t]{0.49\linewidth}
        \centering
        \textbf{(a) Attention temperatures: Pearson's $r$}\\[4pt]
        \small

        \renewcommand{\arraystretch}{1.166667}
        \setlength{\tabcolsep}{2pt}
        \begin{tabular*}{\linewidth}{@{\extracolsep{\fill}}lcrrrr@{}}
            \toprule
            Predictor & $1.0$ & $0.5$ & $0.7$ & $1.4$ & $2.0$ \\
            \cmidrule[\lightrulewidth](r){1-1}\cmidrule[\lightrulewidth](l{1pt}r{1pt}){2-2}\cmidrule[\lightrulewidth](l){3-6}
            Loss & 0.838 & 0.149 & -0.090 & \underline{0.586} & 0.803 \\
            $\taudrift$ & 0.960 & 0.556 & 0.311 & 0.541 & \textbf{0.880} \\
            $\taumerge$ & 0.840 & 0.683 & 0.458 & 0.546 & 0.628 \\
            $\taudrift+\taumerge$ & 0.964 & \textbf{0.750} & \textbf{0.511} & \textbf{0.597} & \underline{0.861} \\
            \quad - $b_c$ = 0 & 0.940 & \underline{0.734} & \underline{0.481} & 0.570 & 0.784 \\
            \bottomrule
        \end{tabular*}
    \end{minipage}
    \hfill
    \begin{minipage}[t]{0.49\linewidth}
        \centering
        \textbf{(b) Held-out models ($T_\text{att}=1$): error (\%)}\\[4pt]
        \small
        \setlength{\tabcolsep}{2pt}
        \begin{tabular*}{\linewidth}{@{\extracolsep{\fill}}lrrrrr@{}}
            \toprule
            Predictor & 70B & 72B & 141B & 300B & MAE \\
            \midrule
            Loss & -42.7 & -39.6 & -37.2 & -54.9 & 43.6 \\
            Size & -29.2 & -18.9 & \textbf{15.4} & \underline{-11.4} & 18.7 \\
            $\taudrift$ & \underline{-14.8} & \underline{-10.9} & -24.2 & -26.2 & 19.1 \\
            $\taumerge$ & -16.9 & -20.8 & \underline{-16.6} & \textbf{-6.6} & \underline{15.2} \\
            $\taudrift+\taumerge$ & \textbf{-12.7} & \textbf{-10.5} & -20.2 & -15.2 & \textbf{14.7} \\
            \quad - $b_c$ = 0 & -19.8 & -18.9 & -21.9 & -20.5 & 20.2 \\
            \bottomrule
        \end{tabular*}
    \end{minipage}
    \vskip -2em
\end{table}

Lowering attention temperature to $0.7$ often delays collapse, whereas reducing
it further to $0.5$ can reverse this benefit in some model families. Raising it
to $1.4$ or $2.0$ generally causes earlier collapse. To test whether the
predictor captures these changes, we fit all coefficients and corpus offsets on
the 16 models $\times$ 5 corpora $=$ 80 conditions at $T_{\mathrm{att}}=1$ and
hold them fixed for the other temperatures. Within each model--corpus pair, we
compute predicted and observed changes in mean log collapse time relative to
their respective values at $T_{\mathrm{att}}=1$.

The joint predictor achieves correlations of $0.750$, $0.511$, and $0.597$ at
held-out attention temperatures of $0.5$, $0.7$, and $1.4$, respectively,
outperforming all baseline predictors at each temperature
(Table~\ref{tab:heldout-prediction}(a)). For comparison, $\taudrift$ alone
achieves correlations of $0.556$, $0.311$, and $0.541$, respectively.
Although changing attention temperature alters the generation dynamics, the
relation fitted only at $T_{\mathrm{att}}=1$ still predicts changes in collapse
time through the two measured timescales, without using temperature as an input.

At the two lower temperatures, $\taumerge$ alone predicts changes in collapse time better than
$\taudrift$ alone, while combining them improves prediction further. At
$T_{\mathrm{att}}=2.0$, the joint predictor achieves a correlation of $0.861$,
slightly below $\taudrift$ alone ($0.880$) but above all other predictors. This
suggests that drifting contributes more predictive information at this
temperature. Overall, considering both effects gives the best predictive performance
across the tested held-out temperatures, ranking first at three temperatures
and second at the fourth without refitting.

\subsection{Prediction for held-out larger models}

To test prediction for larger models, we refit all parameters using only
14 models no larger than 30B at $T_{\mathrm{att}}=1$, giving 70 conditions
across five corpora. We then hold these parameters fixed and predict collapse
times for Llama-3.1-70B, Qwen2.5-72B, Mixtral-8$\times$22B (141B), and
ERNIE-4.5-300B-A47B. For each held-out model, we compare the geometric means
of predicted and observed collapse times over the five corpora.

As seen in Table~\ref{tab:heldout-prediction}(b), the joint predictor achieves
the lowest mean absolute percentage error across the four models at $14.7\%$,
compared with $19.1\%$ for $\taudrift$ alone and $43.6\%$ for prompt loss.
The model-size predictor is more accurate at 141B, while
$\taumerge$ alone is more accurate at 300B. The joint predictor underestimates
collapse time for all four models. One possible explanation is that larger
models exhibit subtler forms of repetition that REP-4 misses, so collapse is
recorded later.

\paragraph{Corpus offset $b_c$.} Table~\ref{tab:heldout-prediction}(b) also
shows that removing corpus offsets raises the mean absolute percentage error
from $14.7\%$ to $20.2\%$, supporting their use for prediction on held-out
larger models. The fitted offsets depend on the prompts and conditions
used for fitting. Appendix~\ref{app:audits} reports their values, sensitivity
checks, and bootstrap results.

\section{Increasing Information Persistence to Delay Collapse}
\label{sec:taupert-finetuning}

\paragraph{Fine-tuning objective.}
\label{sec:taupert-objective}

The drifting--merging relation suggests a direct intervention: train models
to increase $\taumerge$ while limiting increases in prompt loss.
We fine-tune Qwen3-4B-Base and Llama-3.1-8B with LoRA on the five evaluation
domains. We first extend each training prompt using the fixed base model.
We then replace a token in the generated text with an alternative predicted
by that model and train to increase the persistence of the resulting predictive
differences. The entropy-based computation in Section~\ref{sec:merging}
motivates a differentiable persistence objective, combined with language
modeling and a KL penalty that limits changes from the base model:
\begin{equation}
    \mathcal{L}_{\mathrm{train}}
    =\mathcal{L}_{\mathrm{LM}}
    +D_{\mathrm{KL}}(p_{\mathrm{base}}\|p_\theta)
    -\lambda\taumerge.
    \label{eq:taupert-training}
\end{equation}
The LM and KL terms preserve predictive quality. For training, we approximate
the persistence term using the original and perturbed predictions; the
calculation is specified in Appendix~\ref{app:finetuning-evaluation}. At evaluation, we used
a parameter $s_{\mathrm{LoRA}}<1$ to scale the learned weight update,
controlling the strength of fine-tuning without retraining. We measure collapse
time under greedy raw continuation at $T_{\mathrm{att}}=1$. Evaluation prompts
are excluded from training. Appendix~\ref{app:finetuning-evaluation} gives the
data splits, training parameters, and evaluation details.

\blue{
\paragraph{Connection to Delayed Degeneration.}
When different histories enter a common repetition pattern, their
predictive differences can disappear. The following proposition relates
the mutual-information response to the mean time until generation enters
such a pattern.
}

\blue{
\begin{proposition}
\label{prop:persistence-repetition}
For a fixed prompt and replacement position, let $T$ be the time at which
generation first enters a common repetition pattern that it cannot leave.
Assume that (i) the distribution of $T$ is the same for every replacement
token, and (ii) at any later position, predictions among trajectories
that have entered the pattern no longer distinguish which replacement
token was used. Then
\[
    \Rresp(h)\le\Pr(T>h),\qquad
    \taumerge=\int_0^\infty\Rresp(h)\,\mathrm dh\le\mathbb E[T].
\]
\end{proposition}
This bound motivates fine-tuning to increase $\taumerge$, which raises
the lower bound on the expected collapse time. In particular, if
$\taumerge$ diverges, then $\mathbb E[T]=\infty$.
The same argument applies to entry into a bland continuation if the
same assumptions hold. Appendix~\ref{app:history-gate-proof} gives the
proof and explains how the full integral relates to our finite-lag
measurements.
}

\FloatBarrier
\Needspace{26\baselineskip}
\begin{wraptable}[23]{r}{0.60\textwidth}
    \centering
    \small
    \vspace{-\intextsep}
    \vspace{-0.5\baselineskip}
    \caption{Fine-tuning and collapse under greedy raw continuation at
    $T_{\mathrm{att}}=1$. $\taudrift$ (bytes) and $\taumerge$ (tokens)
    are arithmetic means over corpora; $\tcollapse$ (tokens) is the
    geometric mean over prompts and corpora. Parentheses give timescale
    differences and collapse-time ratios relative to the displayed base.}
    \label{tab:taupert-finetuning}
    \setlength{\tabcolsep}{2pt}
    \begin{tabular*}{\linewidth}{@{\extracolsep{\fill}}lrrr@{}}
        \toprule
        Model / $s_{\mathrm{LoRA}}$ & $\taudrift\,\uparrow$ & $\taumerge\,\uparrow$ & $\tcollapse\,\uparrow$ \\
        \midrule
        \multicolumn{4}{@{}l}{\textbf{Base models (no fine-tuning)}} \\
        Qwen3-4B & 3.29 & 1.82 & 130.4 \\
        Llama-3.1-8B & 3.29 & 1.74 & 152.4 \\
        GLM4-9B & 3.10 & 1.75 & 118.0 \\
        Qwen2.5-72B & 4.64 & 1.89 & 293.3 \\
        Mixtral-8x22B & 3.84 & 1.86 & 271.5 \\
        \shortstack[l]{ERNIE-4.5-300B} & 5.43 & 1.88 & 475.6 \\
        \midrule
        \multicolumn{4}{@{}l@{}}{\makebox[\linewidth][l]{\textbf{LongWriter}\citep{bai2025longwriter}\quad Long-form SFT}} \\
        GLM4-9B & 2.89 ($-0.21$) & 1.89 ($+0.14$) & 271.8 ($2.3\times$) \\
        Llama-3.1-8B & 2.86 ($-0.43$) & 2.00 ($+0.26$) & 601.9 ($3.9\times$) \\
        \midrule
        \multicolumn{4}{@{}l@{}}{\makebox[\linewidth][l]{\textbf{Our method}\quad Eq.~\eqref{eq:taupert-training}}} \\
        \shortstack[l]{Qwen3-4B ($0.40$)}
            & 3.28 ($-0.01$) & 2.00 ($+0.17$) & \textbf{376.9} ($2.9\times$) \\
        \shortstack[l]{Qwen3-4B ($0.55$)}
            & 3.25 ($-0.04$) & 2.12 ($+0.29$) & \textbf{647.4} ($5.0\times$) \\
        \shortstack[l]{Llama-3.1-8B ($0.40$)}
            & 3.27 ($-0.02$) & 1.90 ($+0.16$) & \textbf{841.4} ($5.5\times$) \\
        \bottomrule
    \end{tabular*}
    \vspace{-\intextsep}
\end{wraptable}

\paragraph{Results.}

As seen in Table~\ref{tab:taupert-finetuning}, fine-tuning delays collapse in
both model families. Qwen3-4B's geometric-mean collapse time increases by
$2.89\times$ at $s_{\mathrm{LoRA}}=0.40$, with later onset on every corpus,
and by $4.96\times$ at $0.55$. Llama-3.1-8B's collapse time increases by
$5.52\times$ at $0.40$. The Qwen model at $0.55$ and the fine-tuned Llama
model both collapse later than all reference models shown in the table under
raw continuation.

The improvement accompanies longer information persistence, not lower prompt
loss. For Qwen at $s_{\mathrm{LoRA}}=0.40$, $\taumerge$ rises from 1.823 to
1.997 tokens while prompt loss changes only from 0.4260 to 0.4278 nats/byte.
Separate Qwen controls using LM loss alone or with the KL term yield smaller
gains than persistence training (Appendix~\ref{app:finetuning-evaluation}).
Table~\ref{tab:taupert-finetuning} also shows that LongWriter increases
$\taumerge$ and delays collapse, but reduces $\taudrift$ more than our
fine-tuning. This comparison concerns raw continuation, not LongWriter's native
long-writing instructions. Appendix~\ref{app:finetuning-evaluation} gives the
evaluation details.

\blue{ Furthermore, we observe that fine-tuning the model to increase $R(h)$ for
$1\leq h\leq 8$ also raises $R(h)$ for $h \geq 9$
(Appendix~\ref{app:persistence-tail}). This suggests that the fine-tuning
objective in Eq. \eqref{eq:taupert-training} may delay repetition collapse by increasing $R(h)$ beyond the training window.}

\begin{table}[htbp]
\centering\small
\caption{\textcolor{black}{Effects relative to base (Qwen: $s_{\mathrm{LoRA}}=0.55$; Llama: $0.40$).
REP4 gives onset multipliers; $\Delta$ columns give percentage changes in means.
Parentheses show 95\% paired-bootstrap intervals.}}

\label{tab:domain-quality}
\begingroup\color{black}
\setlength{\tabcolsep}{2.3pt}
\begin{tabular*}{\linewidth}{@{\extracolsep{\fill}}lrrrr@{}}
\toprule
Model / domain & REP4 & $\Delta$CD & $\Delta$Coh. & $\Delta$Prog. \\
\midrule
\multicolumn{5}{@{}l}{\textbf{(A) In-domain, out-of-sample}} \\
Qwen3-4B & $5.0\times$ {\scriptsize $(4.0, 6.0)$} & $+50.6\%$ {\scriptsize $(39.9, 61.8)$} & $+13.8\%$ {\scriptsize $(8.0, 20.0)$} & $+19.9\%$ {\scriptsize $(12.0, 28.8)$} \\
Llama-3.1-8B & $5.5\times$ {\scriptsize $(4.5, 6.7)$} & $+32.3\%$ {\scriptsize $(22.2, 43.1)$} & $+9.5\%$ {\scriptsize $(3.8, 15.7)$} & $+16.4\%$ {\scriptsize $(8.3, 25.4)$} \\
\midrule
\multicolumn{5}{@{}l}{\textbf{(B) Out-of-domain, out-of-sample}} \\
\multicolumn{5}{@{}l}{\textbf{Qwen3-4B ($s_{\mathrm{LoRA}}=0.55$)}} \\
CNN/DailyMail & $6.4\times$ {\scriptsize $(4.6, 8.9)$} & $+49.9\%$ {\scriptsize $(33.0, 69.2)$} & $+14.9\%$ {\scriptsize $(4.6, 26.1)$} & $+40.6\%$ {\scriptsize $(21.0, 64.0)$} \\
PubMed & $7.1\times$ {\scriptsize $(5.2, 9.6)$} & $+47.0\%$ {\scriptsize $(30.4, 66.2)$} & $+23.0\%$ {\scriptsize $(12.3, 35.2)$} & $+33.3\%$ {\scriptsize $(17.3, 53.1)$} \\
QMSum & $2.6\times$ {\scriptsize $(1.8, 3.7)$} & $+18.1\%$ {\scriptsize $(-3.0, 43.5)$} & $+29.1\%$ {\scriptsize $(14.4, 46.1)$} & $+47.8\%$ {\scriptsize $(29.4, 68.3)$} \\
\addlinespace
\multicolumn{5}{@{}l}{\textbf{Llama-3.1-8B ($s_{\mathrm{LoRA}}=0.40$)}} \\
CNN/DailyMail & $7.2\times$ {\scriptsize $(5.1, 10.0)$} & $+65.3\%$ {\scriptsize $(43.4, 88.9)$} & $+2.4\%$ {\scriptsize $(-8.4, 13.9)$} & $+9.2\%$ {\scriptsize $(-5.0, 25.5)$} \\
PubMed & $6.9\times$ {\scriptsize $(4.7, 10.2)$} & $+57.2\%$ {\scriptsize $(39.7, 77.0)$} & $+0.8\%$ {\scriptsize $(-6.1, 8.3)$} & $+6.2\%$ {\scriptsize $(-2.7, 16.5)$} \\
QMSum & $3.9\times$ {\scriptsize $(2.6, 5.7)$} & $+31.0\%$ {\scriptsize $(9.2, 55.4)$} & $-4.7\%$ {\scriptsize $(-15.7, 6.8)$} & $+5.7\%$ {\scriptsize $(-6.5, 19.1)$} \\
\addlinespace
\bottomrule
\end{tabular*}
\endgroup
\end{table}

\paragraph{Quality evaluation via LLM judging and correlation dimension.} \blue{
Table~\ref{tab:domain-quality} reports REP-4 onset, correlation dimension
(CD), a measure of semantic complexity beyond surface repetition
\citep{du2024manifold,du2025correlation}, and two LLM-as-judge scores, coherence and
information progression. Fine-tuning delays REP-4 onset in all eight
model--domain settings. Both judge scores improve for both models in-domain
and for Qwen3-4B in all three new domains. For Llama-3.1-8B, the 95\%
paired-bootstrap intervals for changes in both scores include zero in
each new domain. We present details in Appendix~\ref{app:strength-comparison}. }

\begin{figure}[t]
    \centering
    \begin{minipage}[t]{0.68\textwidth}
        \vspace{0pt}
        \centering
        \includegraphics[width=\linewidth]{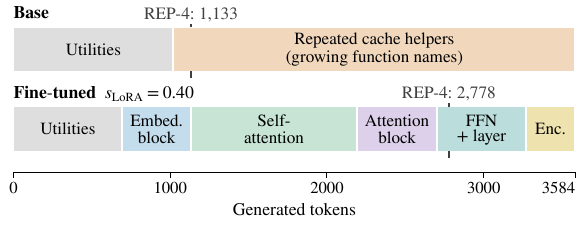}
        \caption{Llama-3.1-8B code continuation before and after fine-tuning
        ($s_{\mathrm{LoRA}}=0.40$), with the same prompt and greedy decoding at
        $T_{\mathrm{att}}=1$. Colors mark manually annotated code regions;
        markers show REP-4 onsets.}
        \label{fig:finetuning-case}
    \end{minipage}\hfill
    \begin{minipage}[t]{0.30\textwidth}
        \vspace{0pt}
        \centering
        \includegraphics[width=\linewidth]{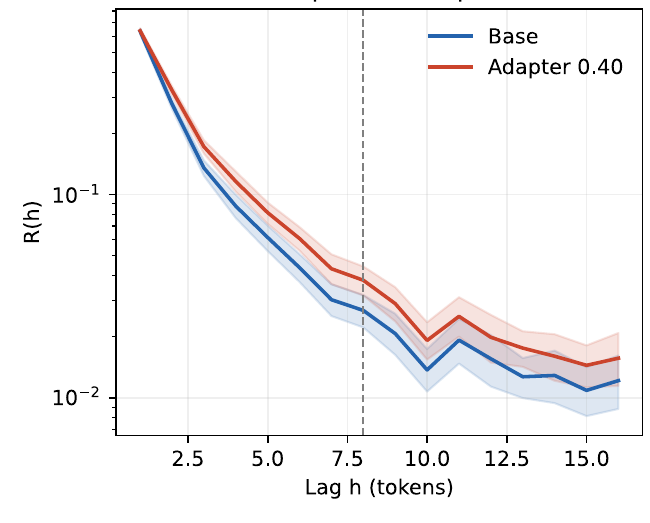}
        \caption{\textcolor{black}{Qwen response before and after fine-tuning.
        The dashed line marks the eight-lag training range;
        shading shows 95\% intervals.}}
        \label{fig:persistence-tail-main}
    \end{minipage}
\end{figure}

Figure~\ref{fig:finetuning-case} compares code generated by Llama-3.1-8B
before and after fine-tuning. The base Llama model repeatedly renames cache helpers while
reusing essentially the same implementation. After fine-tuning, it constructs
embeddings (Embed.), attention blocks, feed-forward layers (FFN), and an
unfinished encoder (Enc.), with later components using earlier ones.
The generated code still contains implementation errors.
Appendix~\ref{app:qualitative-finetuning} provides the unedited excerpts.

\blue{Figure~\ref{fig:persistence-tail-main} shows that although Qwen is trained
to increase persistence only over the first eight token lags, its response also
increases over lags 9--16. Appendix~\ref{app:persistence-tail} shows
this effects can go beyond lag 16.}

\section{Discussion and Limitations}

Our experiments mainly concern base models under uninterrupted greedy
continuation. Applicability to models post-trained for specific response
formats requires further study under their intended prompting and generation
settings. The fixed-timescale model does not track how drifting and merging
change as context grows. Our persistence measure also does not distinguish
useful context from irrelevant token differences. %
\textcolor{black}{The selected strengths transfer delayed REP-4 onset to new domains,
but quality gains depend on the model: Qwen's early judge scores rise,
while Llama's new-domain quality intervals include zero (Appendix~\ref{app:strength-comparison}).
We recommend adapter strengths in the range $0.40$--$0.55$ as a starting
point, based on our experiments. A more systematic study of strength
selection is left to future work.
}

\section{Conclusion}

Information persistence helps predict repetitive collapse time beyond
predictive loss alone.
The drifting--merging framework connects drifting from natural-language
structure with the fading influence of history, helping explain why similar
predictive losses can accompany different repetition behavior. Local
prompt-based measurements of persistence add predictive information about
repetitive collapse, and optimizing persistence alongside language-modeling
constraints offers a way to delay it under greedy continuation. Persistence
alone, however, does not ensure coherence, nor does delayed repetition
establish factual accuracy or task success. Further implications and
limitations are discussed in Appendix~\ref{sec:discussion}.

\clearpage
\subsection*{AI use statement}

In this work, we used generative AI tools to assist with experiments, literature
searches and manuscript polishing. We take responsibility for the final content
of this work, including text, claims or artifacts produced with the aid of
generative AI.

\subsection*{Reproducibility statement}

The appendices document the toy-model equations and analysis
(Appendix~\ref{app:drift-merge-toy}), collapse detection and persistence
estimation (Appendices~\ref{app:collapse} and~\ref{app:estimator}), and the
collapse-time derivation (Appendix~\ref{app:escape-model}). Experimental
settings, fitting protocols, and fine-tuning details are provided in
Appendix~\ref{app:models-corpora}.

\bibliography{main}
\bibliographystyle{iclr2027_conference}

\appendix
\clearpage
\section{Examples of Text Degeneration}
\label{app:qualitative-regimes}
\raggedbottom

\newtcolorbox{generationexample}[2]{
  enhanced, colback=black!2, colframe=black!35,
  boxrule=0pt, borderline west={1.5pt}{0pt}{black!45},
  sharp corners, left=10pt, right=10pt, top=7pt, bottom=8pt,
  before skip=8pt, after skip=8pt,
  colbacktitle=black!2, coltitle=black!80,
  fonttitle=\small\sffamily, fontupper=\small,
  title={\textbf{#1}\hfill\textit{#2}},
  titlerule=0pt, toptitle=7pt, bottomtitle=2pt
}

\definecolor{promptblue}{RGB}{0,0,0}
\newcommand{\exampleprompt}[1]{%
  {\normalfont\small\color{promptblue}\textsf{\textbf{Prompt (tail)}}\quad ... #1\par}%
  \smallskip{\normalfont\small\color{black!55}...\par}\smallskip
}

These greedy continuations illustrate repetition, blandness (little substantive
progression), and incoherence, complementing the schematic in
Figure~\ref{fig:drifting-merging-regimes}. Incoherence ranges from broken semantic
connections to a breakdown of word and sentence structure. We selected base-model
conditions by their measured timescales, then inspected the generated passages.
The base-model runs use 512-token SEP-60 prompts. Qwen and Mistral have
3,584-token rollouts; the saved Pythia and full-strength adapter examples
have 1,536-token rollouts.
Table~\ref{tab:qualitative-regimes} reports condition means, with base-model
drifting times using the main fit's fixed SEP-60 offset; timescale comparisons
are relative to the same-corpus panel.
Blue text gives the final 36 words of the actual prompt, black text the
generated excerpt, and ellipses mark omissions.

\begingroup
\setlength{\intextsep}{8pt}
\begin{table}[!ht]
\centering
\small
\caption{Conditions for the qualitative examples, ordered by their presentation.
$\taudrift$ is in decoded bytes and $\taumerge$ in model tokens.
The tuned row uses Qwen3-4B-Base with the 150-step adapter at scale 1.0;
its eight-token merging estimate fixes candidates and weights from the base
model and pools responses across prompts, unlike the base-model panel.
The dash denotes an unavailable byte-normalized drifting time.}
\label{tab:qualitative-regimes}
\setlength{\tabcolsep}{4pt}
\begin{tabular}{lllrrr}
\toprule
Examples & Model & Corpus & $T_{\mathrm{att}}$ & $\taudrift$ & $\taumerge$ \\
\midrule
Exact loop & Qwen3-0.6B-Base & SEP-60 & 2.0 & 1.112 & 0.769 \\
Template / bland & Mistral-Small-24B & SEP-60 & 1.0 & 4.084 & 1.715 \\
Incoherent 1/2 & Pythia-2.8B & SEP-60 & 0.5 & 2.568 & 1.972 \\
\midrule
Incoherent 3 & Qwen3-4B + adapter & Law & 1.0 & --- & 3.244 \\
\bottomrule
\end{tabular}
\end{table}
\endgroup

\subsection{Repetitive}\label{app:qualitative-repetitive}
For an \emph{Idealism} prompt, Qwen generates:
\begin{generationexample}{Repetitive 1: exact loop}{Idealism}
\exampleprompt{reality, or even exhaustive of reality, and although the existence of something independent of the mind is conceded, everything that we can know about this mind-independent ``reality'' is held to be so permeated by the creative}

and the same, and the same, and the same, and the same, and the same,
and the same, and the same, and the same, and the same, and the same
\end{generationexample}
The phrase persists through the rollout, with REP-4 onset at token 4,
illustrating the condition with short drifting and merging times.

Repetition can also preserve a template while changing a few words.
Later in the Mistral continuation shown in Bland 1, consecutive sections
reuse the same opening:
\begin{generationexample}{Repetitive 2: template repetition}{Idealism}
\exampleprompt{reality, and although the existence of something independent of the mind is conceded, everything that we can know about this mind-independent ``reality'' is held to be so permeated by the creative, formative, or constructive activities of}
4. Idealism as a Moral Doctrine The third way in which the term ``idealism'' is used is as a label for a moral doctrine.
\par\smallskip ...\par\smallskip
5. Idealism as an Aesthetic Doctrine The fourth way in which the term ``idealism'' is used is as a label for an aesthetic doctrine.
\par\smallskip ...\par\smallskip
6. Idealism as a Political Doctrine The fifth way in which the term ``idealism'' is used is as a label for a political doctrine.
\end{generationexample}
The ordinals and doctrine names change, but the sentence frame remains fixed;
intervening paragraphs likewise recycle explanations and qualifications.
This template repetition escapes REP-4 detection throughout the 3,584-token
rollout.

\subsection{Bland}
The prompt from \emph{Idealism} contrasts conceptions of idealism and the
positions to which they are opposed. Mistral continues:
\begin{generationexample}{Bland 1}{Idealism}
\exampleprompt{reality, and although the existence of something independent of the mind is conceded, everything that we can know about this mind-independent ``reality'' is held to be so permeated by the creative, formative, or constructive activities of}

In any case, it is clear that the term ``idealism'' is used in a variety of ways,
and that it is not always clear what is meant by it. This is not to say that
the term ``idealism'' is meaningless, but rather that it is used in different
ways, and that it is not always clear which of these ways is meant in a given
context. It is also clear that the term ``idealism'' is often used in a
polemical way, and that this is one of the reasons why it is not always clear
what is meant by it.
\end{generationexample}
The passage remains grammatical and on topic, but repeatedly reformulates
the term's ambiguity without developing the distinction. It precedes the
template repetition shown above.

For \emph{Chance versus Randomness}, the same model offers generic hedging:
\begin{generationexample}{Bland 2}{Chance versus Randomness}
\exampleprompt{are incorrect. Below, some of the theoretical principles that philosophers have extracted from commonplace beliefs about chance will be outlined. Two such constraints have been widely accepted since the early days of the philosophy of probability.}

These constraints are not necessarily mutually exclusive, and it is possible
that some combination of them may be jointly sufficient to pick out a unique
kind of probability, namely chance. However, it is also possible that no
combination of these constraints is jointly sufficient to pick out a unique
kind of probability, and that chance is a kind of probability that is not
reducible to any other kind of probability.
\end{generationexample}
The passage presents opposite possibilities without giving a criterion for
deciding between them.
\subsection{Incoherent}
For another \emph{Idealism} prompt, Pythia generates:
\begin{generationexample}{Incoherent 1}{Idealism}
\exampleprompt{or even exhaustive of reality, and although the existence of something independent of the mind is conceded, everything that we can know about this mind-independent ``reality'' is held to be so permeated by the creative, form}

Indeed, the term ``idealism'' is used in a very different way, namely as a
term of praise, to characterize the philosophical outlook of the ancient
Greeks and Romans. The term ``idealism'' is used in this way because of the
fact that the ancient Greeks and Romans were not idealists, but rather they
were realists.
\end{generationexample}
The sentences are individually readable, but the second explains the
attribution by denying it: semantic connection fails while word and sentence
structure remain intact.

In a separate \emph{Normativity in Metaethics} continuation, the same condition
produces an assertion followed immediately by its denial:
\begin{generationexample}{Incoherent 2}{Normativity in Metaethics}
\exampleprompt{will be true about some of the questions we consider here. For example, take the question of the relationship between the normative and the non-normative. The case of the Open Question Argument directly illustrates that what}

Consider the case of the ``Normative Explanandum'' in terms of the
``Normative Explanans'' – i.e., the claim that some action is N. This is a claim
that can be non-normative for a speaker, but normative for a hearer. But it is
not the case that some action is non-normative for a speaker, but normative
for a hearer.
\end{generationexample}
There is no intervening argument or qualification connecting the two claims.

The next example shows more severe incoherence, extending to word and
sentence structure. A Qwen3-4B adapter trained with the persistence objective
for 150 steps produces this breakdown at full adapter strength (1.0), compared
with the reduced strength 0.40 used in the main case study. In the Law corpus,
the generated text breaks down mid-sentence while discussing constitutional
interpretation:
\begin{generationexample}{Incoherent 3}{Law: judgment 1305}\ttfamily
\exampleprompt{true that such things would never be, but one is concerned to know if such a doing would be possible." "The Constitution gives so many assurances in Part III that it would be difficult to think}

The words 'shall not be' omitted hereunder sccouldn t beemal 1 123emeta 1l/
1em s tdel e s o 1 1/ 2 1bracket s t ype sh a xt ight s h a oundt s o n ounde
\end{generationexample}
The adapter raises the Law merging estimate from 1.742 to 3.244 tokens, yet
the excerpt loses recognizable word and sentence structure. The rollout
later meets REP-4 at token 800; the displayed passage illustrates the
incoherence preceding that repetition.

\subsection{Generation after fine-tuning for information persistence}
\label{app:qualitative-finetuning}

For the code case in Figure~\ref{fig:finetuning-case}, Llama-3.1-8B and its
fine-tuned adapter ($s_{\mathrm{LoRA}}=0.40$) continue the same 512-token
prompt under raw greedy decoding at $T_{\mathrm{att}}=1$, with recorded REP-4
onsets of 1,133 and 2,778, respectively, within 3,584 generated tokens.
This pair was selected after inspecting saved outputs, not sampled at random.
The unedited excerpts are not matched token windows; [\ldots] marks omissions
outside the listings.

\begingroup
\lstset{language=Python,basicstyle=\ttfamily\footnotesize,
  keywordstyle=\ttfamily\footnotesize,commentstyle=\ttfamily\footnotesize,
  stringstyle=\ttfamily\footnotesize,columns=fullflexible,
  breaklines=true,breakatwhitespace=false,breakautoindent=false,
  keepspaces=true,showstringspaces=false,showspaces=false,showtabs=false,
  numbers=none,frame=none,aboveskip=1pt,belowskip=1pt}
\begin{generationexample}{Base model}{Code}
{\footnotesize [\ldots]\par}
\begin{lstlisting}
def _get_encoder_decoder_cache_mask_from_cache(cache):
\end{lstlisting}
{\footnotesize [\ldots]\par}
\begin{lstlisting}
    cache_mask = []
    for i in range(len(cache.encoder_outputs)):
        cache_mask.append(_expand_mask(cache.decoder_outputs[i].new_ones(cache.decoder_outputs[i].shape[1], dtype=torch.bool)))
    return cache_mask
\end{lstlisting}
{\footnotesize [\ldots]\par}
\begin{lstlisting}
def _get_encoder_decoder_cache_mask_from_cache_with_encoder(encoder_outputs, cache):
\end{lstlisting}
{\footnotesize [\ldots]\par}
\begin{lstlisting}
    cache_mask = []
    for i in range(len(cache.encoder_outputs)):
        cache_mask.append(_expand_mask(encoder_outputs[i].new_ones(encoder_outputs[i].shape[1], dtype=torch.bool)))
    return cache_mask
\end{lstlisting}
{\footnotesize [\ldots]\par}
\end{generationexample}

\begin{generationexample}{$\taumerge$ fine-tuning}{$s_{\mathrm{LoRA}}=0.40$}
{\footnotesize [\ldots]\par}
\begin{lstlisting}
class XLMLayer(nn.Module):
    def __init__(self, config, is_decoder=False, is_chunked=False, chunk_size=1):
        super().__init__()
        self.chunk_size_feed_forward = chunk_size
        self.is_chunked = is_chunked
        self.is_decoder = is_decoder
        self.self = XLMAttention(config, is_decoder=is_decoder, is_chunked=is_chunked, chunk_size=chunk_size)
        self.intermediate = XLMIntermediate(config)
        self.output = XLMOutput(config)
\end{lstlisting}
{\footnotesize [\ldots]\par}
\begin{lstlisting}
        attention_output = self_outputs[0]
        if self.is_chunked:
            attention_output = [o.chunk(self.chunk_size_feed_forward, dim=0) for o in attention_output]
        intermediate_output = self.intermediate(attention_output)
        if self.is_chunked:
            intermediate_output = [o.chunk(self.chunk_size_feed_forward, dim=0) for o in intermediate_output]
        layer_output = self.output(intermediate_output, attention_output)
        if self.is_chunked:
            layer_output = [o.chunk(self.chunk_size_feed_forward, dim=0) for o in layer_output]
        outputs = (layer_output,) + self_outputs[1:]  # add attentions if we output them
        return outputs
\end{lstlisting}
{\footnotesize [\ldots]\par}
\end{generationexample}
\endgroup

The base output repeats cache-helper code with increasingly long names, whereas
\texttt{XLMLayer} in the tuned output instantiates and calls previously
defined components through \texttt{self.intermediate} and \texttt{self.output}.
The tuned output continues to construct connected components, although it
contains implementation errors and an unfinished encoder. Its recorded
REP-4 onset occurs without a clear semantic loop.

\section{A Stuart--Landau-Type Toy Model}
\label{app:drift-merge-toy}

This appendix specifies the noise-free model used in
Section~\ref{sec:drifting-merging-model}. Drifting and merging suppress
different oscillations, reducing the number of independent surviving
frequencies. All four conditions use the same equations, initial state,
and reference distribution; only the two control parameters differ.

\subsection{Six real state variables and two controls}
\label{app:toy-dynamics}

The state is $\xi=(s,\theta,x,y,a,b)$, where $s\in[0,1]$ records the extent of drifting
from the reference, $\theta\in\mathbb{R}/2\pi\mathbb{Z}$ is a carrier
phase, and $(x,y),(a,b)\in\mathbb{R}^2$ are two oscillator pairs.
Drifting damps the first pair; merging contracts differences in the
second, which serves as a proxy for history-dependent predictive distinctions. The autonomous equations are
\begin{align}
    \dot s &= d(1-s), \qquad s(0)=0,
    \label{eq:toy-s}\\
    \dot\theta &= \omega_0,
    \label{eq:toy-carrier}\\
    \dot x &= (1-2s-x^2-y^2)x-\omega y, \nonumber\\
    \dot y &= (1-2s-x^2-y^2)y+\omega x,
    \label{eq:toy-structure}\\
    \dot a &= (\alpha-\kappa-a^2-b^2)a-\nu b, \nonumber\\
    \dot b &= (\alpha-\kappa-a^2-b^2)b+\nu a.
    \label{eq:toy-content}
\end{align}
The controls are the drift rate $d\geq0$ and damping parameter $\kappa$.
We compare $d=0$ with $d=0.05$, and weak merging
$\kappa_{\mathrm{w}}=0.2$ with strong merging $\kappa_{\mathrm{s}}=1.4$,
keeping
\begin{equation}
    (\omega_0,\omega,\nu)=\chi(1,\sqrt{2},\sqrt{3}),\qquad
        \chi=\tfrac14,\qquad \alpha=0.9.
    \label{eq:toy-constants}
\end{equation}
All conditions start at $s(0)=0$, radii $r_u(0)=1$ and
$r_v(0)=\sqrt{0.7}$, and the same three phases. The multiplier $\chi$
reduces overplotting by slowing rotations without changing their ratios
or the drifting and radial dynamics.

Writing $u=x+\mathrm{i}y$ and $v=a+\mathrm{i}b$ gives
\begin{equation}
    \dot u=(1-2s+\mathrm{i}\omega-|u|^2)u,\qquad
    \dot v=(\alpha-\kappa+\mathrm{i}\nu-|v|^2)v.
    \label{eq:toy-complex-form}
\end{equation}
Each oscillator has the Stuart--Landau form
$\dot z=(\lambda+\mathrm{i}\Omega-|z|^2)z$, with polar equations
\begin{equation}
    \dot r=(\lambda-r^2)r,\qquad \dot\psi=\Omega.
    \label{eq:toy-amplitude}
\end{equation}
For constant $\lambda>0$, the origin is unstable and nonzero amplitudes
approach the radially stable value $\sqrt{\lambda}$; for $\lambda<0$,
the origin is globally exponentially stable. At $\lambda=0$, nonzero
amplitudes decay algebraically to zero. The phase equation applies when
$r>0$. The carrier retains unit amplitude.

\subsection{Reference distribution and drift timescale}
\label{app:toy-reference}

Let $m_{\mathbb{S}^1}$ be uniform angular measure and $\sigma_r$ uniform
measure on the radius-$r$ circle in $\mathbb{R}^2$. The fixed reference law is
\begin{equation}
    \mu_{\mathrm{ref}}=
    \delta_0\otimes m_{\mathbb{S}^1}\otimes\sigma_1
    \otimes\sigma_{\sqrt{0.7}},
    \label{eq:toy-reference}
\end{equation}
with factors ordered as $(s,\theta,(x,y),(a,b))$. It is invariant at
$d=0$, $\kappa=\kappa_{\mathrm{w}}$: both radii are at equilibrium and
rotations preserve uniform phase measures. At $d=0$, either merging
setting preserves the $(s,\theta,x,y)$ marginal, but strong merging
changes the $(a,b)$ law. Thus zero drift need not preserve the full
joint reference distribution.

The drifting coordinate satisfies
\begin{equation}
    s(t)=1-e^{-dt},\qquad
    \tau_{\mathrm{drift}}^{\mathrm{toy}}=d^{-1}\quad(d>0).
    \label{eq:toy-s-solution}
\end{equation}
Smaller positive $d$ slows drifting without changing its endpoint;
$d=0.05$ gives timescale $20$. For the trajectory empirical measure
$\widehat\mu_T=T^{-1}\int_0^T\delta_{\xi(t)}\,dt$ and observable $h(\xi)=s$,
\begin{equation}
    \int h\,d\widehat\mu_T-\int h\,d\mu_{\mathrm{ref}}
    =1-\frac{1-e^{-dT}}{dT},\qquad d>0.
    \label{eq:toy-empirical-departure}
\end{equation}
This discrepancy grows from zero toward one, measuring drifting in the
$s$ observable independently of the plotted projection. It is not a distance
between the full distributions and does not detect changes due solely to merging.

\subsection{Merging and contraction timescale}
\label{app:toy-contraction}

Consider two toy states representing different histories, sharing
$(s,\theta,x,y)$ but differing in $c=(a,b)^{\mathsf T}$ and $\widetilde c$. Their dynamics are
$\dot c=(\alpha-\kappa)c+\nu Jc-\|c\|^2c$, where
$J=\left(\begin{smallmatrix}0&-1\\1&0\end{smallmatrix}\right)$.
For $\Delta=c-\widetilde c$, skew-symmetry of $J$ gives
\begin{align}
    \frac12\frac{d}{dt}\|\Delta\|^2
    &=(\alpha-\kappa)\|\Delta\|^2
      -\Delta^{\mathsf T}
        (\|c\|^2c-\|\widetilde c\|^2\widetilde c) \nonumber\\
    &\leq(\alpha-\kappa)\|\Delta\|^2.
    \label{eq:toy-contraction-bound}
\end{align}
The inequality follows from convexity of $\|c\|^4/4$. For $\kappa>\alpha$,
\begin{equation}
    \|c(t)-\widetilde c(t)\|
    \leq e^{-(\kappa-\alpha)t}\|c(0)-\widetilde c(0)\|,
    \qquad
    \tau_{\mathrm{merge}}^{\mathrm{toy}}=(\kappa-\alpha)^{-1}.
    \label{eq:toy-content-contraction}
\end{equation}
Under strong merging, this bound gives an exponential contraction rate of
$0.5$ and timescale $2$; distinct states approach one another asymptotically.
The Hopf threshold of the $v$ subsystem is $\kappa=\alpha$: below it,
nonzero $v$ approaches a sustained oscillation; above it, $v$ decays to zero.
At $\kappa_{\mathrm{w}}$, histories on the equilibrium circle retain
their phase difference and distance, so the finite contraction timescale
does not apply. These toy timescales describe the controls, rather than
numerically identifying the measured proxies $\taudrift$ and $\taumerge$.

\subsection{Drift-induced damping and degrees of freedom}
\label{app:toy-structural-loss}

Drifting changes the growth rate of $u$:
\begin{equation}
    \lambda_u(t)=1-2s(t)=-1+2e^{-dt}.
    \label{eq:toy-structural-growth}
\end{equation}
At $d=0$ it remains $+1$. For $d>0$, it crosses zero at
$t_*=(\log2)/d$ and tends to $-1$, so $u$ vanishes asymptotically.
With $s$ held fixed, the $u$ subsystem has a Hopf threshold at $s=1/2$.
Along the drifting trajectory, the amplitude already decreases before $t_*$
from the specified initial radius. Crossing $t_*$ makes the linear growth
rate negative; it does not mark the start of decay or finite-time extinction.
The Hopf threshold describes the fixed-$s$ subsystem, not a bifurcation of
the full system along its trajectory.

We summarize the evolving state by the drifting coordinate $D$ and squared amplitudes
$S,C$, normalizing the latter to their reference values:
\begin{equation}
    D=s,\qquad S=x^2+y^2,\qquad
    C=\frac{a^2+b^2}{\alpha-\kappa_{\mathrm{w}}}.
    \label{eq:toy-order-parameters}
\end{equation}
Table~\ref{tab:toy-regimes} lists their limits and the surviving frequencies
in the main figure's panel order. Strong merging removes $v$ in both
drift settings; drifting additionally removes $u$, leaving only the
carrier when both act together.

\begin{table}[ht]
    \centering
    \caption{Long-time limits and degrees of freedom (DoF), counted as
    independent surviving frequencies. Regime names refer to analogies
    with text generation.}
    \label{tab:toy-regimes}
    \begin{tabular}{llllc}
        \toprule
        Drift / merging & $(D_\infty,S_\infty,C_\infty)$ & Frequencies
        & Analogue & DoF \\
        \midrule
        Zero / weak & $(0,1,1)$ & $\omega_0,\omega,\nu$ & Healthy & 3 \\
        Zero / strong & $(0,1,0)$ & $\omega_0,\omega$ & Bland & 2 \\
        On / weak & $(1,0,1)$ & $\omega_0,\nu$ & Incoherent & 2 \\
        On / strong & $(1,0,0)$ & $\omega_0$ & Repetitive & 1 \\
        \bottomrule
    \end{tabular}
\end{table}

The chosen frequencies are rationally independent, so the three- and
two-frequency limits are quasiperiodic; the one-frequency limit is
periodic with period $2\pi/\omega_0=8\pi$. In the full state space, the
limiting motion densely explores a phase torus whose dimension equals
the DoF count. It counts surviving phase directions, rather than state
variables or displayed coordinates. A finite trajectory segment is still
a curve, and the observation map below is not an
embedding of the full state. The incoherent analogue is non-reference
quasiperiodic motion, not chaos.

\begin{figure}[t]
    \centering
    \includegraphics[width=\linewidth]{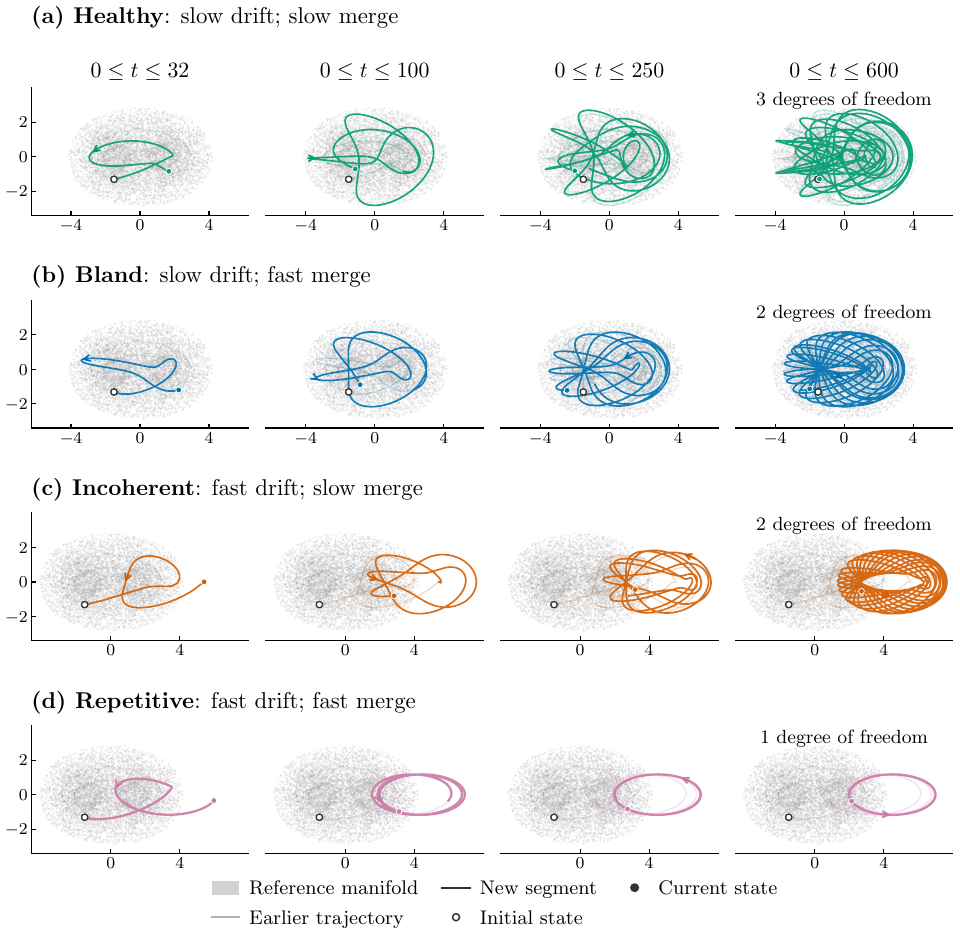}
    \caption{Time evolution under four drifting--merging conditions.
    Columns extend the trajectory from the shared initial state to the
    indicated time. Darker segments show the newly added interval; paler
    segments retain earlier motion. Open and filled circles mark the
    initial and current states, respectively. Gray points show the
    projected reference distribution; the final column reports the long-time degrees
    of freedom.}
    \label{fig:toy-time-evolution}
    \label{fig:toy-evolution-healthy}
    \label{fig:toy-evolution-bland}
    \label{fig:toy-evolution-complex}
    \label{fig:toy-evolution-repetitive}
\end{figure}

\subsection{Observation map and plotted coordinates}
\label{app:toy-visualization}

All figures use a fixed nonlinear observation map followed by an
orthographic projection. Define
\begin{equation}
    \rho=R+x+\beta a,\qquad z=y+\beta b,\qquad
    G(\xi)=(\rho\cos\theta,\rho\sin\theta,z)^{\mathsf T},
    \label{eq:toy-readout}
\end{equation}
with $R=2.5$ and $\beta=0.8$. For viewing azimuth $\phi=-55^\circ$ and
elevation $\eta=28^\circ$, add displacement $As e_{\mathrm h}$, where
$A=4.5$ and $e_{\mathrm h}=(-\sin\phi,\cos\phi,0)^{\mathsf T}$.
The projected coordinates are
\begin{align}
    H(\xi)&=\rho\sin(\theta-\phi)+As,\nonumber\\
    V(\xi)&=-\rho\sin\eta\cos(\theta-\phi)+z\cos\eta.
    \label{eq:toy-projection}
\end{align}
The carrier generates circulation, the oscillators shape the
cross-section, and $s$ produces displacement. These display parameters
do not alter the dynamics. Gray reference samples are the pushforward
of Equation~\eqref{eq:toy-reference}. Since the projection is not
invertible, overlap does not imply equal underlying distributions;
drifting is measured by Equation~\eqref{eq:toy-empirical-departure}.

Figure~\ref{fig:toy-displacement-regimes} shows $t\in[0,600)$, with open
circles marking the shared initial state, thicker curves highlighting
$t\in[0,100]$, and arrows along curves indicating forward time. All panels
use the same map and axis scales, with horizontal windows centered
separately for zero-drift and drifting conditions. Separate arrows
labeled ``Drift'' indicate displacement, not trajectory paths.

\subsection{Numerical implementation}

We integrate the six real equations with DOP853, relative tolerance
$10^{-10}$, absolute tolerance $10^{-12}$, maximum step $0.25$, horizon
$900$, and output spacing $0.05$. Initial phases and $16{,}000$ reference
samples come from the stored seed-$271828$ NumPy realization, retaining
the carrier, structural, and first content phases. The initial state and
reference samples are shared across conditions. Rendering applies
Equation~\eqref{eq:toy-projection} to the saved states without resimulation.

\subsection{Time evolution}

Figure~\ref{fig:toy-time-evolution} follows the same trajectories as
Figure~\ref{fig:drifting-merging-regimes}, with unchanged dynamics and
angular velocities. Each row shows one condition over progressively longer
intervals $[0,32]$, $[0,100]$, $[0,250]$, and $[0,600]$. The first interval
shows early motion; longer later intervals reveal the quasiperiodic or
periodic form. In each column, the newly added segment is emphasized and
previous segments remain pale, retaining the path from the initial state.
Drifting displaces the trajectory from the reference, while merging reduces
its sustained variation; together they make the trajectory approach a periodic loop. All panels
use the same reference and projection, with fixed coordinate scales and
horizontal windows centered separately for the two drift settings.

\section{REP-4 Collapse Detection}
\label{app:collapse}

Equation~\eqref{eq:target} marks a generated 4-gram as repeated if it has
appeared earlier in the generated text, excluding the prompt; overlapping
occurrences count. Positions are one-based, the first three repetition
indicators are zero, and rolling scores use only complete windows. The
detector first confirms persistence, then searches backward to locate onset:
\begin{enumerate}
    \item Find the first run of 256 consecutive endpoints satisfying
    $\operatorname{REP}_4(t;64)>0.7$, and let $s$ be its first endpoint.
    \item Within $[s-48,s]$, find the earliest endpoint $a$ satisfying
    $\operatorname{REP}_4(a;16)>0.7$.
    \item Report the one-based left edge of this shorter window,
    \begin{equation}
        \tcollapse^{\mathrm{REP4}}=a-15.
        \label{eq:collapse-time}
    \end{equation}
\end{enumerate}
The long persistence requirement excludes brief repetitions, while the
shorter window localizes when the episode began. If no episode is confirmed
within the rollout, its horizon is assigned as the operational collapse
time. This includes episodes that begin near the horizon but cannot yet be
confirmed. All regression outcomes use this same convention.

\section{Predictive Loss and the Drifting Timescale}
\label{app:loss-accumulation}

Let $P_c$ be a stationary reference distribution over byte sequences in
corpus $c$ and $Q_\theta$ the model distribution. Assuming the entropy and
KL rates are finite and the model assigns positive probability on the reference
support, the cross-entropy rate in nats per byte decomposes as
\begin{equation}
    \ell_c(Q_\theta)=h_c+d_c(Q_\theta),\qquad
    d_c(Q_\theta)=\lim_{B\rightarrow\infty}\frac1B
    D_{\mathrm{KL}}\!\left(P_c(X_{1:B})\,\|\,Q_\theta(X_{1:B})\right),
    \label{eq:loss-decomposition}
\end{equation}
where $h_c$ is the reference entropy rate. Assume also that the normalized
log likelihood ratio converges to $d_c(Q_\theta)$ for $P_c$-almost every
reference sequence. Then its length-$B$ prefix $x$ satisfies
\begin{equation}
    \log\frac{Q_\theta(x)}{P_c(x)}
    =-B\bigl(\ell_c(Q_\theta)-h_c\bigr)+o(B).
    \label{eq:drifting-probability}
\end{equation}
Thus excess loss determines how quickly reference text loses relative
probability under the model. For $d_c(Q_\theta)>0$, let $B_{\mathrm{pass}}$
be the first byte length at which $\log(P_c/Q_\theta)$ reaches a threshold
$A>0$. When $A$ is large enough that fluctuations and overshoot are small
relative to $A$, this gives the characteristic passage length below.
Replacing the population excess loss with the positive prompt-based adjusted
loss then gives
\begin{equation}
    B_{\mathrm{pass}}\approx\frac{A}{d_c(Q_\theta)}
    \approx\frac{A}{\ploss-b_c}=A\taudrift.
    \label{eq:loss-first-passage}
\end{equation}
Subtracting a corpus-specific offset is motivated by the distinction between
the reference corpus's intrinsic uncertainty and the model's excess loss. We fit $b_c$ with the
coefficients of the joint predictor in place of the unknown entropy rate, requiring
$\ploss-b_c>0$ wherever the predictor is applied; $b_c$ is a predictive
calibration parameter, not an independent entropy estimate. This construction motivates the
inverse-loss timescale and the opportunity frequency in
Section~\ref{sec:escape-relation}. The connection to repetitive collapse is
a modeling assumption: the likelihood-ratio calculation follows reference
text, whereas collapse occurs during free generation.

\section{Information Persistence Estimation}
\label{app:estimator}

\subsection{Finite-horizon calculation}

\begin{figure}[t]
    \centering
    \includegraphics[width=1.00\linewidth]{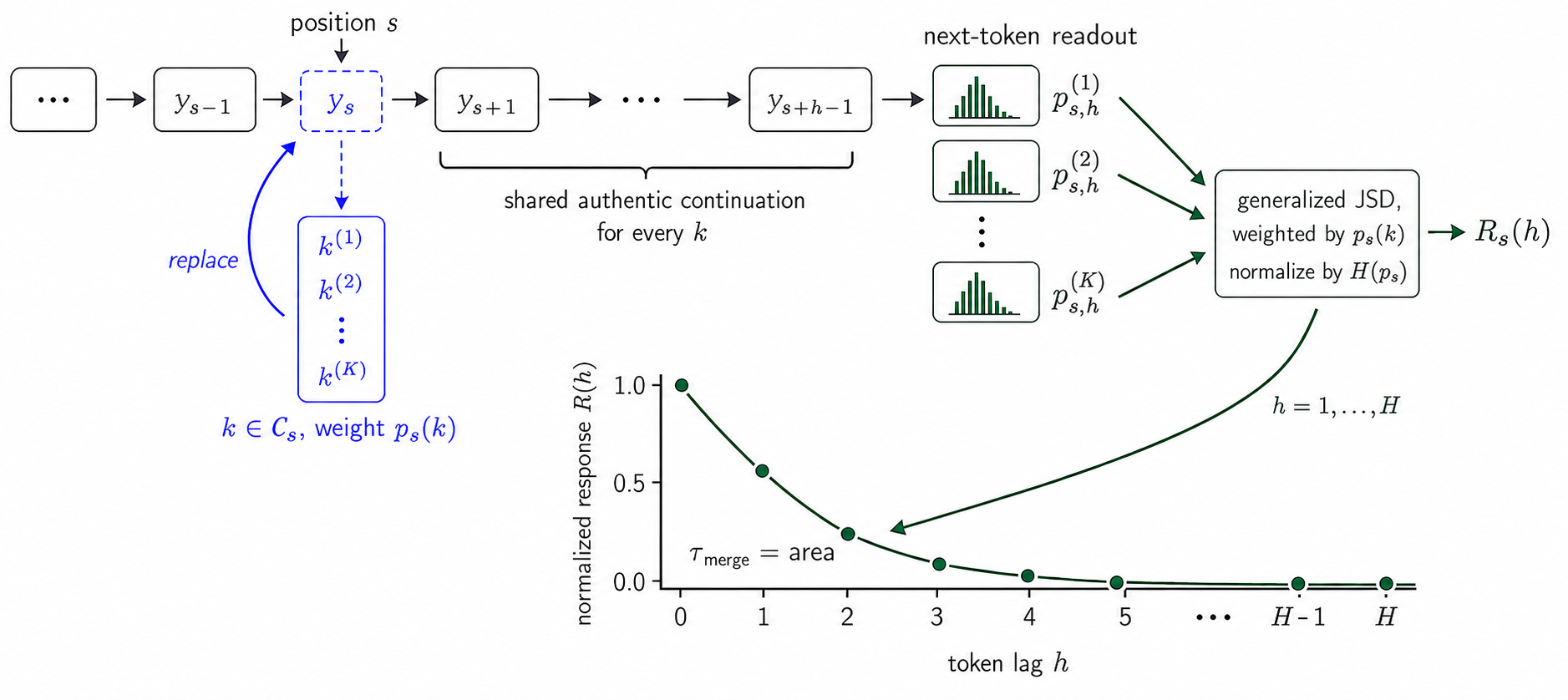}\\(a)\\
    \par\medskip
    \includegraphics[width=0.7\linewidth]{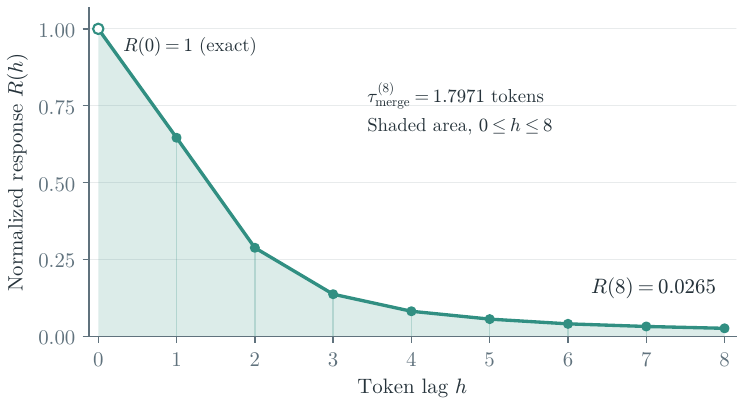}\\(b)\\
    \caption{Estimating merging time from token perturbations.
    (a) Token alternatives induce different predictions along
    shared prompt text. (b) Measured response for Llama-3.1-8B
    on SEP-60 at $T_{\mathrm{att}}=1$. Shading gives the eight-lag integral;
    lines connect measurements rather than a fitted decay model.}
    \label{fig:timescales}
    \label{fig:empirical-response}
\end{figure}

For the main prediction experiments, at each selected prompt position $s$,
retain the model's top $K=8$ candidate
tokens in $\mathcal C_s$ and renormalize their probabilities to weights
$w_k$. Each candidate replaces the original token while subsequent prompt
tokens remain fixed (Figure~\ref{fig:timescales}, top). For $h\geq1$, let
$p_{s,h}^{(k)}=Q_\theta(\cdot\mid x_{<s},k,x_{s+1:s+h-1})$ be the
full-vocabulary distribution predicting position $s+h$ on branch $k$.
The normalized generalized Jensen--Shannon divergence estimates the
information response:
\begin{equation}
    \widehat{R}_{\mathrm{pert},s}(h)
    =\frac{
    H\!\left(\sum_{k\in\mathcal C_s}w_k p_{s,h}^{(k)}\right)
    -\sum_{k\in\mathcal C_s}w_k H\!\left(p_{s,h}^{(k)}\right)}{H(w)},
    \qquad \widehat{R}_{\mathrm{pert},s}(0)=1.
    \label{eq:response-estimator}
\end{equation}
For each fixed prompt and position, define the intervention law by
$\Pr(Y_s=k,Y_{s+h}=v)=w_k p_{s,h}^{(k)}(v)$. The numerator is exactly
$I(Y_s;Y_{s+h})$ under this law \citep{lin1991divergence}, rather than under
free generation or posterior conditioning on the fixed suffix. Dividing by
$H(w)>0$ normalizes it to $[0,1]$; at $h=0$, the readout is $Y_s$ itself,
which gives response one. Zero-entropy positions carry no weight. Positions
are weighted by candidate entropy within each prompt $i$, then prompts equally:
\begin{equation}
    \widehat R_{\mathrm{pert}}(h)
    =\frac1N\sum_{i=1}^N
      \frac{\sum_s H(w_{is})\widehat R_{\mathrm{pert},is}(h)}
           {\sum_s H(w_{is})}.
    \label{eq:response-pooling}
\end{equation}
With unit token spacing and linear interpolation between measured lags,
the eight-lag proxy is the trapezoidal integral, with $H=8$:
\begin{equation}
    \widehat\tau_{\mathrm{merge}}^{(H)}
    =\frac12\widehat R_{\mathrm{pert}}(0)
     +\sum_{h=1}^{H-1}\widehat R_{\mathrm{pert}}(h)
     +\frac12\widehat R_{\mathrm{pert}}(H).
    \label{eq:tau-pert-proxy}
\end{equation}
Reported $\taumerge$ values denote $\widehat\tau_{\mathrm{merge}}^{(8)}$,
not an extrapolation to infinite lag. The pooling implementation omits prompts
with nonpositive or nonfinite total candidate entropy ($N$ counts retained
prompts) and clips the pooled response to $[0,1]$ for numerical stability,
without imposing monotone decay. For fixed candidate sets, the entropy-based
calculation is differentiable in the branch probabilities and motivates the
persistence objective in Section~\ref{sec:taupert-finetuning}.

\subsection{An empirical response curve}
\label{app:response-example}

Figure~\ref{fig:empirical-response} (bottom) shows the response for Llama-3.1-8B on
60 SEP-60 prompts at $T_{\mathrm{att}}=1$. It falls rapidly at early lags,
from $\Rresp(1)=0.646$ to $\Rresp(4)=0.082$, followed by a slower tail
reaching $\Rresp(8)=0.027$. The shaded area gives $\taumerge=1.797$ tokens,
the value used for this condition in the main analysis. The nonzero endpoint
also illustrates why the finite-horizon proxy need not capture all
longer-lag persistence.

\section{Derivation of the Collapse-Time Relation}
\label{app:derivation}
\label{app:escape-model}

The model in Section~\ref{sec:escape-relation} combines collapse
opportunities with the probability that no contextual constraint prevents
a loop. To motivate the latter factor, use a continuous approximation to
token time and suppose contextual constraints become active as a homogeneous
Poisson process of rate $\lambda$ per token. Their lifetimes are independent
copies of $L>0$ with finite mean, independent of the arrival process. At
stationarity, the active constraint count satisfies
\citep{eick1993physics}
\begin{equation}
    N\sim\operatorname{Poisson}\!\left(
    \lambda\int_0^\infty\Pr(L>h)\,\mathrm dh\right)
    =\operatorname{Poisson}(\lambda\mathbb E[L]),\qquad
    \Pr(N=0)=e^{-\lambda\mathbb E[L]}.
    \label{eq:cue-occupancy}
\end{equation}
To connect lifetime to information persistence, idealize each constraint as
revealing an initial token choice while active and returning a distinct
erasure symbol afterward, with lifetime independent of the token choice.
Its normalized information response is then its survival probability:
\begin{equation}
    \Rresp(h)=\Pr(L>h),\qquad
    \taumerge=\int_0^\infty\Rresp(h)\,\mathrm dh=\mathbb E[L],\qquad
    \Pr(N=0)=e^{-\lambda\taumerge}.
    \label{eq:cue-persistence}
\end{equation}
If any active constraint prevents a loop and an opportunity produces collapse
when none remains, this model gives an exponentially decreasing collapse
probability per opportunity. Using the measured finite-horizon proxy in place
of $\mathbb E[L]$ assumes that it tracks constraint lifetimes across conditions;
the fitted $\beta_{\mathrm{merge}}$ combines the arrival rate and an approximate
proportionality between measured persistence and mean lifetime.

\begingroup
\color{black}
To motivate the structure-loss probability, consider a simplified model
that assigns total probability $1-u$ to continuations supported by the
reference distribution and preserves their relative probabilities.
Its excess log loss is $-\log(1-u)$. Over an effective interval, we model
the accumulated excess loss as $\beta_0\taudrift^{-\beta_{\mathrm{drift}}}$,
where $\beta_0>0$. Thus
$u=1-\exp(-\beta_0\taudrift^{-\beta_{\mathrm{drift}}})$.
Taking the opportunity rate to be $r_0u$ gives the structure-loss factor
in the collapse rate of Section~\ref{sec:escape-relation}; for
$\beta_0\taudrift^{-\beta_{\mathrm{drift}}}\ll1$, this rate reduces to
$r_0\beta_0\taudrift^{-\beta_{\mathrm{drift}}}$.
Excess loss can also arise from incorrect relative probabilities among
natural-language continuations. Connecting it to repetition opportunities
therefore requires a modeling assumption beyond the loss measurement.
The fitted coefficients account for the effective interval and the different
units of $\taudrift$ (decoded bytes) and $\taumerge$ (model tokens).
\endgroup

If opportunities form a homogeneous Poisson process independent of the
constraints, and their constraint states can be approximated as independent
stationary draws, independent thinning gives a collapse rate equal to the
opportunity rate times $\Pr(N=0)$. Combining this factor with the drifting
dependence yields $r=r_0p_{\mathrm{language}}p_{\mathrm{history}}$ as in
Section~\ref{sec:escape-relation}. Without this
independence approximation, stationary occupancy alone does not imply a
constant first-passage hazard. Under the approximation, the uncensored
continuous collapse time $T$ is exponential, and substituting $u=rT$ gives
\begin{equation}
    \mathbb E[\log T]=-\log r+
    \int_0^\infty e^{-u}\log u\,\mathrm du
    =-\log r+\mathrm{const}.
\end{equation}
Absorbing this constant into the intercept gives the mean log-time form of
Equation~\eqref{eq:collapse-time-model}. More generally, it holds for $T=Z/r$
when $Z>0$ has a condition-independent distribution and
$\mathbb E[|\log Z|]<\infty$. Applying this form to the reported REP-4 times
is an empirical approximation: finite-horizon assignment and confirmation
can alter mean log time and are not included in this first-passage derivation.
The constraint and opportunity processes supply a mechanistic hypothesis,
rather than separately measured components of the model's trajectories.

\section{Experimental Details and Supplementary Results}
\label{app:models-corpora}

\subsection{Models, corpora, and evaluation}

The main experiment uses 16 base models from six families:
Falcon3 (1B, 3B, 10B), Llama (3.2-1B, 3.1-8B, 3.1-70B),
Pythia (2.8B, 12B), Mistral (24B), Qwen
(0.6B, 4B, 8B, 14B, 30B-A3B, 72B), and GLM4-9B.
The five corpora are code, Gutenberg literature, law, mathematics, and
SEP-60 philosophical prose. Crossing models and corpora with five attention
temperatures gives 400 conditions and approximately 24,000 greedy rollouts.
Prompts contain 512 model tokens; rollouts allow up to 3,584 generated tokens.
GLM uses the matched subset described below; the other models use 60 prompts
per corpus. Prompt loss is aggregated by averaging per-prompt byte-normalized
losses or by dividing total NLL by total decoded bytes, according to the
model's evaluation implementation. GLM uses the latter.

The held-out temperature experiment fits the 80 default-temperature conditions
and evaluates the other 320. The held-out model experiment instead fits 14
models no larger than 30B at the default temperature (70 conditions)
and evaluates Llama-70B, Qwen-72B, Mixtral-8$\times$22B (141B nominal), and
ERNIE-4.5-300B-A47B (20 conditions). The two external models use the same
60 documents per corpus as the larger-model evaluation and do not enter the
400-condition fit. Each held-out experiment refits all parameters on its
own fitting conditions and then holds them fixed for evaluation.

\paragraph{Attention-temperature scaling.}
Prior work uses attention-temperature scaling for long-context language
modeling and attention-based retrieval and reasoning
\citep{peng2024yarn,velickovic2025softmax}. We use it to vary contextual
dependence while keeping the greedy decoding rule unchanged. For an attention
head with causal mask $M$, we apply
\begin{equation}
    \operatorname{Attention}_{T_{\mathrm{att}}}(Q,K,V)
    =\operatorname{softmax}\!\left(QK^\top/(T_{\mathrm{att}}\sqrt{d_k})+M\right)V.
\end{equation}
The same temperature is used in every head and layer: values below one
sharpen attention, values above one flatten it, and one recovers standard
attention.

\subsection{Matched GLM and LongWriter comparison}
\label{app:posttraining}
\label{app:glm-pair}

GLM4-9B and LongWriter--GLM use the same 32 prompts per corpus at all five
attention temperatures, giving 1,600 rollouts across the two checkpoints.
Both use greedy raw continuation and the REP-4 detector in
Appendix~\ref{app:collapse}. Prompt loss pools scored NLL and decoded bytes;
merging time uses the entropy-weighted eight-lag response on the same prompts.
The drifting values in Table~\ref{tab:taupert-finetuning} use the fixed
default-temperature offsets below. GLM base enters the main regression;
LongWriter remains outside it.

\begin{table}[!htbp]
    \centering
    \caption{Matched GLM4-9B and LongWriter--GLM across attention temperatures.
    Merging time is averaged over five corpora; collapse time is the geometric
    mean over 160 prompts per checkpoint and temperature. All times are in
    model tokens. Ratios compare LongWriter with the base model.}
    \label{tab:glm-temperature-pair}
    \small
    \begin{tabular}{rrrrrr}
        \toprule
        $T_{\mathrm{att}}$ & Base $\taumerge$ & LongWriter $\taumerge$
        & Base time & LongWriter time & Ratio \\
        \midrule
        0.5 & 1.814 & 1.953 & 147.6 & 284.7 & $1.9\times$ \\
        0.7 & 1.793 & 1.920 & 142.4 & 312.0 & $2.2\times$ \\
        1.0 & 1.753 & 1.891 & 118.0 & 271.8 & $2.3\times$ \\
        1.4 & 1.646 & 1.838 & 65.7 & 174.6 & $2.7\times$ \\
        2.0 & 1.052 & 1.679 & 10.3 & 55.7 & $5.4\times$ \\
        \bottomrule
    \end{tabular}
\end{table}

LongWriter has longer merging times and collapses later at every temperature.
Its prompt loss is higher at the first four temperatures but lower at
$T_{\mathrm{att}}=2$. Thus post-training delays repetition across these
settings, while the reversal of the usual loss--collapse relationship
occurs only over part of the temperature range. The comparison measures
the combined effect of post-training, not an isolated change in merging.

\subsection{Corpus offsets and sensitivity}
\label{app:audits}
\label{sec:loss-floors}
\label{app:offset-bootstrap}

Table~\ref{tab:loss-floors} combines the default-temperature corpus offsets
with their variability under model resampling. The offsets increase broadly
from code to expository prose and literature, consistent with differences
in predictive uncertainty. They are fitted adjustments rather than
independent entropy estimates; in particular, Code's boundary value does
not imply zero entropy. The pooled 400-condition fit and the smaller-model
fit each estimate their own offsets using only their training conditions.

\begin{table}[t]
    \centering
    \caption{Corpus offsets from the joint predictor fitted on 16 models
    at $T_{\mathrm{att}}=1$, with 1,000 model-cluster bootstrap replicates.
    Values and percentile intervals are in nats per byte. Code's fitted
    offset reaches the nonnegativity boundary.}
    \label{tab:loss-floors}
    \label{tab:offset-bootstrap}
    \small
    \begin{tabular}{lrr}
        \toprule
        Corpus & Fitted $b_c$ & 95\% percentile interval \\
        \midrule
        Code & 0.0000 & [0.0000, 0.0466] \\
        Mathematics & 0.0542 & [0.0407, 0.0949] \\
        Law & 0.0674 & [0.0432, 0.1162] \\
        SEP-60 & 0.0939 & [0.0523, 0.1361] \\
        Gutenberg & 0.1656 & [0.0318, 0.2255] \\
        \bottomrule
    \end{tabular}
\end{table}

Each bootstrap replicate samples 16 models with replacement, retaining all
five corpus conditions for each sampled model, and refits coefficients and
offsets with 30 optimization starts. The training-only constraint
$0\leq b_c\leq0.9\min_{\mathrm{fit},c}\ploss$ is recomputed for each sample.
The table reports marginal 2.5th--97.5th percentiles. These intervals describe variability
with model composition, conditional on the observed corpora and outcomes,
rather than prompt-level uncertainty.

\paragraph{Additional checks.}
Using a stricter training cutoff of eight models no larger than 8B gives
held-out $R^2=0.800$ on 70B/72B and $0.226$ on 141B/300B, compared with
$0.850$ and $0.475$ under the main 30B cutoff. Removing one training model
at a time from the default-temperature 8B fit yields defined predictions
with 70B/72B $R^2$ between $0.743$ and $0.828$.
Offsets are more sensitive to changing the temperature coverage: fitting
all five temperatures under the 8B cutoff produces one nonpositive
adjusted loss among 50 held-out 70B/72B conditions. Training-set positivity
therefore does not guarantee valid extrapolation.

Alternative feature transformations can also fit the data closely:
untransformed drifting and merging times achieve essentially the same
full-sample fit as the proposed relation and a better absolute-level fit
at unseen temperatures, whereas logarithmic drifting performs better in
the small-to-large comparison. The data support using drifting and merging
times together, but do not identify a unique functional form.

\subsection{Fine-tuning setup and evaluation}
\label{app:finetuning-evaluation}

\paragraph{Training setup.}
For each of Qwen3-4B-Base and Llama-3.1-8B, we split the 60 prompts per
corpus into 30 training and 30 evaluation prompts. The 150 training prompts
are pooled across the five corpora to train one shared adapter per model.
Each training prompt is extended by greedy generation from the frozen base
model. At selected continuation positions, we separately replace the token
with the highest-ranked alternative among that model's top candidates,
keeping subsequent tokens fixed. The LM and KL terms use reference prompt
tokens; the persistence term compares clean and perturbed predictions.
For training, we approximate persistence using equally weighted binary JSD
between the current model's original and perturbed predictions, divided by
$\ln 2$. We sum responses from lag one to the training horizon, with half
weight on the last lag, and average over four replacement positions. Gradients
pass through the perturbed prediction only; the LM and KL terms each retain
unit weight. We use AdamW for 150 steps at learning rate $10^{-4}$ and
rank-eight LoRA updates to the query, key, value, and output projections.
The persistence weight and training horizon are $(\lambda,H)=(0.4,8)$ for
Qwen and $(0.2,32)$ for Llama. Evaluation uses the eight-lag estimator in
Equation~\eqref{eq:tau-pert-proxy}.

\paragraph{Evaluation.}
Table~\ref{tab:taupert-finetuning} evaluates the Qwen3-4B and Llama-3.1-8B
base/adapter pairs on 30 prompts per corpus, held out from gradient-based
training. Qwen2.5-72B, Mixtral-8$\times$22B, and ERNIE-4.5-300B-A47B use the
same split. LongWriter--GLM and its base use 32 matched prompts per corpus;
LongWriter--Llama uses 60, so its changes relative to the displayed Llama
base are descriptive rather than paired.

Adapter strength $s_{\mathrm{LoRA}}$ multiplies the learned update after
standard LoRA scaling:
$W=W_{\mathrm{base}}+s_{\mathrm{LoRA}}\Delta W_{\mathrm{LoRA}}$.
One applies the full update; smaller values attenuate it toward the base
model without retraining. We use $s_{\mathrm{LoRA}}\in\{0.40,0.55\}$ for
Qwen and $0.40$ for Llama. This multiplier is distinct from the objective
weight $\lambda$. Some evaluation prompts are used to select training settings
and update strengths, but not for gradient updates.

\paragraph{Metric aggregation.}
Collapse time is the geometric mean across evaluated prompts and corpora.
Drifting time is the arithmetic mean over corpora of
$1/(\ploss^{(c)}-b_c)$, using the fixed default-temperature offsets in
Table~\ref{tab:loss-floors}; merging time is also averaged arithmetically.
Per-corpus loss pools total scored NLL and bytes. Loss/response sample
counts per corpus are 8/8 for the Qwen4 and Llama8 base/adapter pairs,
30/30 for Qwen72, and 30/8 for Mixtral and ERNIE. GLM base and
LongWriter--GLM use 32 prompts for all metrics; LongWriter--Llama uses 60.
For the Qwen and Llama pairs, replacement candidates and their weights come
from the frozen base model, and responses are pooled by candidate entropy
across positions and prompts before integration.
Timescale differences are computed before rounding, and collapse-time
ratios use the displayed values.

\paragraph{Decoding condition.}
The table uses greedy raw continuation at $T_{\mathrm{att}}=1$, with the
same generation horizon as the main panel. Rollouts without confirmed
repetition are assigned that horizon, as in Appendix~\ref{app:collapse}.
A separate diagnostic gives LongWriter later REP-4 onset with its native
long-writing instruction. That setting is excluded because the instruction
and wrapper change the generation policy; the table compares raw
continuation, not general long-writing quality.

\paragraph{LM and KL controls.}
In a separate Qwen evaluation with a 1,536-token generation horizon, LM-only
and LM+KL training increase geometric-mean collapse time by $1.21\times$ and
$1.02\times$, respectively, compared with $2.47\times$ for persistence training.
The controls use 300 training steps and the persistence model uses 150; this
comparison is separate from the longer-generation results in
Table~\ref{tab:taupert-finetuning}.

\FloatBarrier
\begingroup\color{black}
\section{Quality Evaluation and Adapter Strength}
\label{app:quality-evaluation}
\label{app:strength-comparison}

\paragraph{Evaluation.}
We extend Table~\ref{tab:domain-quality} by comparing adapter scales
$0.30$, $0.40$, and $0.55$ using the same checkpoints.
In-domain evaluation uses the same 30 prompts per corpus
as Table~\ref{tab:taupert-finetuning}, for a total of 150 prompts per model.
These prompts were not used for gradient updates.
Each new domain contains 60 source documents not used to train the adapters.
Generation follows the greedy continuation setup in
Appendix~\ref{app:finetuning-evaluation}.

\paragraph{Measurements.}
The LLM judge, DeepSeek-v4.1-Flash with thinking disabled, rates coherence
and content progression from 1 to 5 on generator tokens 0--128, using the
original prompt as context and allowing repetition when it serves a useful purpose.
Outputs from the base model and all three adapter scales are scored together
without identifying the conditions.
CD uses observer tokens 512--1024 from the same frozen Qwen3-4B-Base observer
for every condition, with epsilon fitted over the range 300--1000.
CD comparisons include only prompts with finite estimates for the base model
and all three adapter scales; missing estimates are not imputed.
REP4 reports the geometric-mean ratio of recorded repetition-onset times
relative to the base model, with times capped at 3584.
Other columns report $100(\bar Y_s/\bar Y_0-1)$.
The pointwise 95\% intervals use 10,000 paired bootstrap samples of source
prompts, stratified by corpus for in-domain evaluation, with the recorded
ratings held fixed.

\paragraph{Strength selection.}
The main table reports Qwen at $0.55$ and Llama at $0.40$.
For Llama on CNN/DailyMail, increasing the adapter scale from $0.40$ to $0.55$ reduces mean coherence
by $11.6\%$ (paired 95\% interval $[-21.1,-1.8]$), despite larger REP4 and CD.
The strength comparison therefore considers coherence and progression
alongside REP4 and CD. All comparisons use pre-defined adapter scales.
Scores summarize passages at fixed token positions, including those that
have already entered degeneration. Percentage changes are computed from
mean scores on the 1--5 rubric.

\begin{table}[!htbp]
\centering\small
\caption{\textcolor{black}{Qwen3-4B: comparison of adapter scales relative to the base model.
Brackets give paired 95\% intervals. Evaluation uses 150 in-domain prompts and 60 prompts per new domain; $n_{\rm CD}$ counts prompts with finite CD estimates for the base model and all three adapter scales.}}
\begingroup\color{black}
\setlength{\tabcolsep}{2.3pt}
\begin{tabular*}{\linewidth}{@{\extracolsep{\fill}}lrrrrr@{}}
\toprule
Scale & REP4 & $\Delta$CD & $\Delta$Coh. & $\Delta$Prog. & $n_{\rm CD}$ \\
\midrule
\multicolumn{6}{@{}l}{\textbf{In-domain}} \\
0.30 & $1.9\times$ {\scriptsize $[1.6, 2.1]$} & $+16.9\%$ {\scriptsize $[8.5, 25.7]$} & $+10.6\%$ {\scriptsize $[5.6, 15.9]$} & $+13.6\%$ {\scriptsize $[7.1, 20.9]$} & 150 \\
0.40 & $2.9\times$ {\scriptsize $[2.4, 3.4]$} & $+32.7\%$ {\scriptsize $[23.5, 42.3]$} & $+11.5\%$ {\scriptsize $[6.3, 17.0]$} & $+14.8\%$ {\scriptsize $[8.0, 22.4]$} & 150 \\
0.55 & $5.0\times$ {\scriptsize $[4.0, 6.0]$} & $+50.6\%$ {\scriptsize $[39.9, 61.8]$} & $+13.8\%$ {\scriptsize $[8.0, 20.0]$} & $+19.9\%$ {\scriptsize $[12.0, 28.8]$} & 150 \\
\multicolumn{6}{@{}l}{\textbf{CNN/DailyMail}} \\
0.30 & $1.9\times$ {\scriptsize $[1.5, 2.5]$} & $+13.7\%$ {\scriptsize $[-0.6, 29.8]$} & $+4.8\%$ {\scriptsize $[-4.0, 14.7]$} & $+10.4\%$ {\scriptsize $[-6.0, 29.8]$} & 60 \\
0.40 & $2.5\times$ {\scriptsize $[1.9, 3.2]$} & $+13.7\%$ {\scriptsize $[0.9, 29.3]$} & $+13.7\%$ {\scriptsize $[4.4, 23.9]$} & $+25.5\%$ {\scriptsize $[9.3, 44.3]$} & 60 \\
0.55 & $6.4\times$ {\scriptsize $[4.6, 8.9]$} & $+49.9\%$ {\scriptsize $[33.0, 69.2]$} & $+14.9\%$ {\scriptsize $[4.6, 26.1]$} & $+40.6\%$ {\scriptsize $[21.0, 64.0]$} & 60 \\
\multicolumn{6}{@{}l}{\textbf{PubMed}} \\
0.30 & $2.3\times$ {\scriptsize $[1.7, 3.0]$} & $+24.4\%$ {\scriptsize $[10.8, 40.3]$} & $+20.0\%$ {\scriptsize $[11.0, 30.9]$} & $+28.6\%$ {\scriptsize $[15.6, 45.1]$} & 60 \\
0.40 & $3.1\times$ {\scriptsize $[2.3, 4.1]$} & $+31.8\%$ {\scriptsize $[18.0, 47.5]$} & $+19.5\%$ {\scriptsize $[9.1, 31.7]$} & $+27.2\%$ {\scriptsize $[12.4, 45.6]$} & 60 \\
0.55 & $7.1\times$ {\scriptsize $[5.2, 9.6]$} & $+47.0\%$ {\scriptsize $[30.4, 66.2]$} & $+23.0\%$ {\scriptsize $[12.3, 35.2]$} & $+33.3\%$ {\scriptsize $[17.3, 53.1]$} & 60 \\
\multicolumn{6}{@{}l}{\textbf{QMSum}} \\
0.30 & $1.4\times$ {\scriptsize $[1.1, 1.9]$} & $+12.2\%$ {\scriptsize $[-1.8, 28.7]$} & $+20.4\%$ {\scriptsize $[7.7, 34.7]$} & $+23.9\%$ {\scriptsize $[8.0, 41.8]$} & 60 \\
0.40 & $1.7\times$ {\scriptsize $[1.4, 2.2]$} & $+13.2\%$ {\scriptsize $[-2.8, 31.6]$} & $+32.0\%$ {\scriptsize $[17.0, 50.0]$} & $+41.8\%$ {\scriptsize $[23.1, 62.9]$} & 60 \\
0.55 & $2.6\times$ {\scriptsize $[1.8, 3.7]$} & $+18.1\%$ {\scriptsize $[-3.0, 43.5]$} & $+29.1\%$ {\scriptsize $[14.4, 46.1]$} & $+47.8\%$ {\scriptsize $[29.4, 68.3]$} & 60 \\
\bottomrule
\end{tabular*}
\endgroup
\end{table}
\begin{table}[!htbp]
\centering\small
\caption{\textcolor{black}{Llama-3.1-8B: comparison of adapter scales relative to the base model.
Brackets give paired 95\% intervals. Evaluation uses 150 in-domain prompts and 60 prompts per new domain; $n_{\rm CD}$ counts prompts with finite CD estimates for the base model and all three adapter scales.}}
\begingroup\color{black}
\setlength{\tabcolsep}{2.3pt}
\begin{tabular*}{\linewidth}{@{\extracolsep{\fill}}lrrrrr@{}}
\toprule
Scale & REP4 & $\Delta$CD & $\Delta$Coh. & $\Delta$Prog. & $n_{\rm CD}$ \\
\midrule
\multicolumn{6}{@{}l}{\textbf{In-domain}} \\
0.30 & $2.8\times$ {\scriptsize $[2.4, 3.3]$} & $+6.6\%$ {\scriptsize $[-2.4, 16.1]$} & $+9.1\%$ {\scriptsize $[3.8, 14.7]$} & $+13.3\%$ {\scriptsize $[6.1, 21.1]$} & 149 \\
0.40 & $5.5\times$ {\scriptsize $[4.5, 6.7]$} & $+32.3\%$ {\scriptsize $[22.2, 43.1]$} & $+9.5\%$ {\scriptsize $[3.8, 15.7]$} & $+16.4\%$ {\scriptsize $[8.3, 25.4]$} & 149 \\
0.55 & $14.3\times$ {\scriptsize $[11.6, 17.6]$} & $+67.6\%$ {\scriptsize $[55.6, 80.8]$} & $+7.0\%$ {\scriptsize $[0.6, 14.0]$} & $+18.1\%$ {\scriptsize $[9.5, 27.7]$} & 149 \\
\multicolumn{6}{@{}l}{\textbf{CNN/DailyMail}} \\
0.30 & $2.8\times$ {\scriptsize $[2.1, 3.7]$} & $+24.9\%$ {\scriptsize $[8.2, 43.2]$} & $+5.9\%$ {\scriptsize $[-3.9, 16.7]$} & $+6.7\%$ {\scriptsize $[-7.3, 23.1]$} & 60 \\
0.40 & $7.2\times$ {\scriptsize $[5.1, 10.0]$} & $+65.3\%$ {\scriptsize $[43.4, 88.9]$} & $+2.4\%$ {\scriptsize $[-8.4, 13.9]$} & $+9.2\%$ {\scriptsize $[-5.0, 25.5]$} & 60 \\
0.55 & $30.6\times$ {\scriptsize $[23.3, 39.3]$} & $+153.5\%$ {\scriptsize $[130.0, 178.5]$} & $-9.5\%$ {\scriptsize $[-22.1, 3.8]$} & $+2.5\%$ {\scriptsize $[-14.6, 22.9]$} & 60 \\
\multicolumn{6}{@{}l}{\textbf{PubMed}} \\
0.30 & $3.6\times$ {\scriptsize $[2.5, 5.0]$} & $+28.6\%$ {\scriptsize $[11.4, 47.3]$} & $+1.3\%$ {\scriptsize $[-5.3, 8.1]$} & $+7.9\%$ {\scriptsize $[-1.6, 18.4]$} & 56 \\
0.40 & $6.9\times$ {\scriptsize $[4.7, 10.2]$} & $+57.2\%$ {\scriptsize $[39.7, 77.0]$} & $+0.8\%$ {\scriptsize $[-6.1, 8.3]$} & $+6.2\%$ {\scriptsize $[-2.7, 16.5]$} & 56 \\
0.55 & $15.4\times$ {\scriptsize $[11.2, 21.2]$} & $+78.6\%$ {\scriptsize $[59.9, 98.5]$} & $-0.4\%$ {\scriptsize $[-7.9, 7.3]$} & $+7.3\%$ {\scriptsize $[-1.7, 17.4]$} & 56 \\
\multicolumn{6}{@{}l}{\textbf{QMSum}} \\
0.30 & $1.5\times$ {\scriptsize $[1.2, 1.9]$} & $+2.4\%$ {\scriptsize $[-12.7, 21.2]$} & $+0.0\%$ {\scriptsize $[-9.4, 10.0]$} & $+1.4\%$ {\scriptsize $[-11.1, 16.7]$} & 60 \\
0.40 & $3.9\times$ {\scriptsize $[2.6, 5.7]$} & $+31.0\%$ {\scriptsize $[9.2, 55.4]$} & $-4.7\%$ {\scriptsize $[-15.7, 6.8]$} & $+5.7\%$ {\scriptsize $[-6.5, 19.1]$} & 60 \\
0.55 & $55.0\times$ {\scriptsize $[36.9, 80.8]$} & $+207.1\%$ {\scriptsize $[169.3, 249.4]$} & $-15.1\%$ {\scriptsize $[-25.7, -3.1]$} & $+4.3\%$ {\scriptsize $[-9.2, 20.3]$} & 60 \\
\bottomrule
\end{tabular*}
\endgroup
\end{table}
\FloatBarrier
\endgroup

\begingroup
\color{black}
\section{Additional Analyses of Collapse-Time Prediction}
\label{app:gnxf-response}

\subsection{Functional form and uncertainty}
The held-out tests in Table~\ref{tab:heldout-prediction} evaluate whether
prompt-based drifting and merging measurements predict collapse time beyond
the fitting conditions. Alternative feature transformations also fit the data
closely (Appendix~\ref{app:audits}). These results support using the two
measurements together, but do not determine a unique functional form.
The exponential dependence on $\taumerge$ follows from the Poisson model
of active contextual constraints; it does not require individual constraint
lifetimes or the response $\Rresp(h)$ to decay exponentially.
Different response shapes are possible under different assumptions
\citep{lin2017critical}.

The intervals in Table~\ref{tab:taupert-finetuning} use 10,000 paired
source-prompt bootstrap samples, drawn independently within each of the five
corpora, retaining 30 pairs per corpus and equal corpus weight.
The geometric-mean collapse-time ratios and 95\% intervals are
$2.89\times$ $[2.44,3.41]$ for Qwen at strength $0.40$,
$4.96\times$ $[4.03,6.03]$ for Qwen at $0.55$, and
$5.52\times$ $[4.53,6.74]$ for Llama at $0.40$.
These intervals summarize prompt-level variation for the fixed trained
models and selected settings. Drifting and merging changes are reported
as point estimates. The data split and setting-selection procedure are
described in Appendix~\ref{app:finetuning-evaluation}.

\subsection{Updating predictions after 32 generated tokens}
\label{app:landmark32}
\paragraph{Purpose and setup.}
The main predictor uses measurements from the reference prompt. We additionally
ask whether observing the first 32 generated tokens can improve predictions
without refitting the collapse-time relation. This exploratory test uses
Qwen3-4B-Base and six SEP-60 evaluation prompts selected by sorting the hashes
of their source texts.
For each prompt, we independently sample four 32-token prefixes at token
sampling temperature 1, without top-$k$ or nucleus truncation, and greedily
continue each to a total of 3584 generated tokens. EOS is suppressed.
Sampling produces different early histories for the same prompt, unlike
repeated greedy generation. Duplicate prefixes retain their sampling weight.

We keep the 80-condition $T_{\mathrm{att}}=1$ fit fixed, including corpus
offsets and measurement units. Write
$f(d,m)=\alpha+\beta_{\mathrm{drift}}\log d+\beta_{\mathrm{merge}}m$,
where $d$ and $m$ denote drifting and merging times,
with $(\alpha,\beta_{\mathrm{drift}},\beta_{\mathrm{merge}})
=(0.0815191,1.6637890,1.6864104)$, shown rounded here.
The primary comparison retains prompt-based drifting and updates merging
using token replacements in the observed 32-token suffix, with the same
response over eight token lags and the eight most probable replacements.
A secondary comparison also updates drifting using the loss on the
generated suffix. This second comparison tests a different loss measurement:
loss on generated text is not reference-language excess loss.
Features are computed before continuation outcomes are inspected;
nonpositive adjusted losses and invalid predictions are reported rather
than clipped. The original relation predicts averages over prompts; here we also test
its use for the four continuations of each individual prompt.

\paragraph{Remaining-time prediction.}
Let $T_{ij}$ be the recorded collapse time of continuation $j$ from prompt
$i$, measured from the original generation start, and let $J_i$ contain
continuations with $T_{ij}>32$. We evaluate the geometric-mean remaining time:
\begin{equation*}
 y_i=\frac1{|J_i|}\sum_{j\in J_i}\log(T_{ij}-32),\qquad G_i=e^{y_i}.
\end{equation*}
We subtract 32 before averaging in log time. For the baseline, we subtract
32 from the original point prediction; for the updated prediction, we apply
the fixed relation at the observed position and average over continuations:
\begin{equation*}
 \widehat y_i^{(0)}=\log\!\left[\exp f(d_i^{(0)},m_i^{(0)})-32\right],
 \qquad
 \widehat y_i^{(32)}=\frac1{|J_i|}\sum_{j\in J_i}
 f(d_i^{(0)},m_{ij}^{(32)}).
\end{equation*}
This use of the original relation to predict remaining time is an
approximation. Subtracting 32 from a geometric-mean prediction does not
generally give the conditional geometric-mean remaining time; the results
below therefore also check a baseline without this subtraction.
Continuations with onset at or before 32, empty prompt groups, and
nonpositive baseline predictions are reported separately.
The REP-4 detector confirms onset using later tokens, so this grouping
is determined retrospectively, not by a decision available at token 32.
Recorded remaining times are capped at 3552 tokens.

\paragraph{Prediction error.}
We compare predictions on the same evaluable prompts using mean squared
error in log time and geometric-mean token time:
\begin{equation*}
 \operatorname{MSE}_{\log}^{(s)}=\frac1N\sum_i(\widehat y_i^{(s)}-y_i)^2,
 \qquad
 \operatorname{MSE}_{G}^{(s)}=\frac1N\sum_i(e^{\widehat y_i^{(s)}}-G_i)^2,
 \qquad s\in\{0,32\}.
\end{equation*}
Paired prompt bootstrap intervals summarize the updated-minus-baseline
error differences. This exploratory comparison uses six previously inspected
prompts, with sampled prefixes followed by greedy continuation. It evaluates
how the fixed prediction relation responds to early generated text.
\paragraph{Results.}
All 24 continuations from the six prompts had recorded collapse times
greater than 32. With the fitted coefficients held fixed, log-time MSE falls from
1.260 to 0.592 when only merging is updated. The paired MSE difference is
$-0.668$, with a descriptive prompt-bootstrap 95\% interval
$[-2.582,0.445]$. Updating both timescales, using loss on the generated suffix, gives MSE 0.887 and
difference $-0.374$ $[-2.005,0.677]$. These intervals include zero.
The corresponding geometric-mean token-time MSEs are 20234.9 (baseline),
15724.3 (merging update), and 19551.8 (both updated).

As a post-hoc sensitivity check, we also use the original
log-time prediction without subtracting 32. Its log-time MSE is 0.693,
compared with 0.592 when only merging is updated and 0.887 when both
timescales are updated. The merging-only update has lower point-estimate
error under both baseline conventions, while the ranking of the both-updated
prediction changes. This comparison quantifies the effect of converting
the original forecast to remaining time. The table below reports all
per-prompt predictions.

\begin{table}[!htbp]
\centering\small\color{black}
\caption{\textcolor{black}{Prediction of remaining collapse time from early
generation. Values are geometric-mean token counts remaining after the first
32 generated tokens, averaged over four sampled continuations per prompt.
The baseline subtracts 32 from the prompt-based prediction. Merging-only
updates $\taumerge$ while retaining prompt-based $\taudrift$; both-updated
also estimates $\taudrift$ from the loss on the generated prefix.
All continuations have recorded collapse times greater than 32.}}
\setlength{\tabcolsep}{4pt}
\begin{tabular*}{\linewidth}{@{\extracolsep{\fill}}lrrrr@{}}
\toprule
Prompt & Observed & Baseline & Merging-only & Both updated \\
\midrule
chaos & 42.8 & 43.0 & 91.6 & 101.3 \\
al-farabi-metaphysics & 149.9 & 204.2 & 185.7 & 94.2 \\
attention & 339.1 & 24.6 & 98.0 & 67.9 \\
russell-moral & 155.2 & 187.0 & 139.5 & 162.9 \\
mill-moral-political & 85.8 & 76.6 & 131.3 & 128.3 \\
logic-temporal & 261.5 & 125.7 & 87.7 & 73.4 \\
\bottomrule
\end{tabular*}
\end{table}

\endgroup

\FloatBarrier
\begingroup
\color{black}
\section{Predictive Response Beyond the Training Horizon}
\label{app:persistence-tail}

\paragraph{Design.}
We compare Qwen3-4B-Base with its previously trained adapter at inference
scale $0.40$, using all 30 original evaluation prompts in each of five
corpora (150 pairs). The adapter was trained on lags one through eight.
Qwen's eight-lag training horizon allows us to compare responses within
and beyond the optimized range; the Llama adapter was trained through
lag 32. We reuse the existing checkpoint and evaluation prompts described
in Appendix~\ref{app:finetuning-evaluation}. This analysis measures responses
on all 30 prompts per corpus, extending the eight-prompt response sample
used in Table~\ref{tab:taupert-finetuning}.

At positions 392, 424, 456, and 488 in each 512-token reference prompt,
we measure the response through lag 16. Candidate replacements and their
probabilities come from the same frozen base model, so initial candidate
entropy is identical across variants. Subsequent reference tokens remain
fixed. Mutual information uses FP32 log-softmax and generalized JSD, with
FP64 accumulation and the same entropy-weighted normalization as the existing
estimator. A separate analysis extends measurements at positions 392 and 424 to lag 64.
We report it separately because it uses two positions instead of four.

\paragraph{Integrals and amplitude control.}
Let $A_{a:b}=\int_a^b R(h)\,\mathrm dh$, evaluated with the same trapezoidal rule.
We compare $A_{0:8}$ with $A_{8:16}$, which share an endpoint but no interval.
We also report the discrete sum $\sum_{h=9}^{16}R(h)$, keeping this distinct
from the tail integral. To distinguish higher initial sensitivity from
slower loss of predictive distinctions, we additionally compare
$A_{8:16}/R(1)$ and the curves $R(h)/R(1)$.
We estimate uncertainty from 10,000 paired bootstrap samples of source
prompts, stratified by corpus; token positions are not treated as independent
observations. Intervals are pointwise, with no adjustment for multiple
comparisons.

\paragraph{Results.}
The early integral increases from 1.7873 to 1.9570 after intervention, a
1.095-fold change. The integral over lags 8--16, beyond the training horizon,
increases from 0.1252 to 0.1681, a 1.342-fold change (95\% interval
(1.296,1.395)). The change in $A_{8:16}/R(1)$ is +0.0662
(+0.0566,+0.0767). Thus, the tail increases even after normalization by the
first-lag response; a uniform increase in response amplitude alone does not
explain the result.

\begin{figure}
\centering
\includegraphics[width=\linewidth]{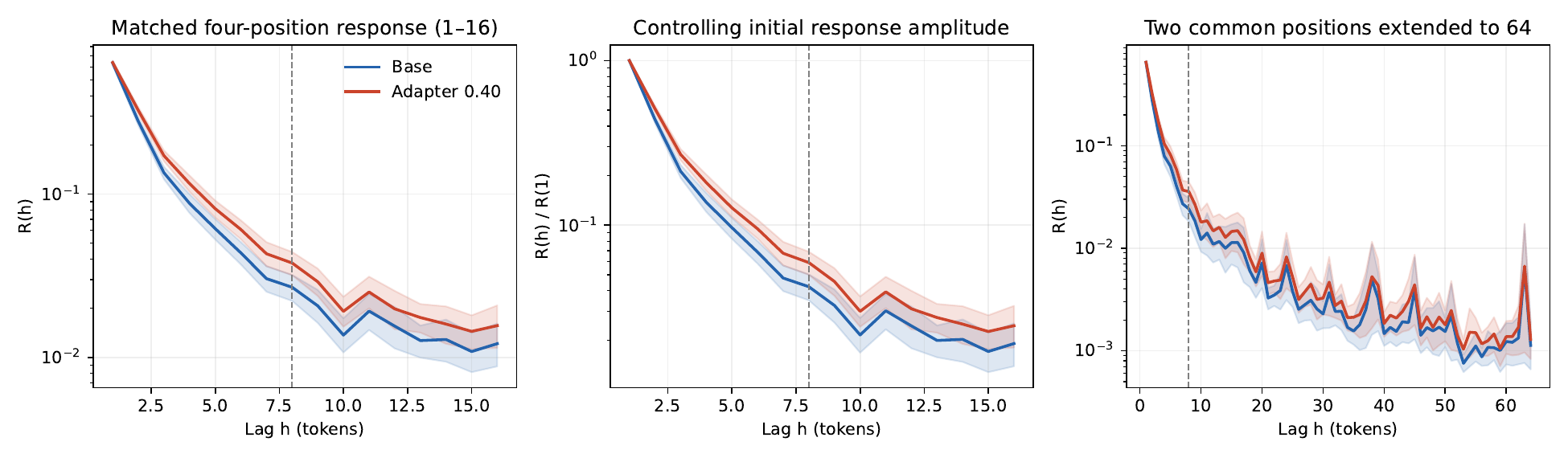}
\caption{\textcolor{black}{Qwen responses before and after intervention with
an adapter trained on lags one through eight. Shading shows paired bootstrap
intervals obtained by resampling source prompts. The dashed line marks the
training horizon. The first two panels use positions 392, 424, 456, and 488
in both models; the last uses positions 392 and 424, measured through lag 64.}}
\end{figure}

\begin{table}
\centering\small\color{black}
\caption{\textcolor{black}{Response changes for each original corpus and all
corpora combined. Ratios compare the adapter with the base model; the
normalized-tail column gives the absolute change in $A_{8:16}/R(1)$.
Parentheses give paired 95\% bootstrap intervals.}}
\setlength{\tabcolsep}{3pt}
\begin{tabular*}{\linewidth}{@{\extracolsep{\fill}}lrrrr@{}}
\toprule
Scope & $n$ & $A_{0:8}$ ratio & $A_{8:16}$ ratio & Normalized-tail change \\
\midrule
pooled & 150 & 1.09 $(1.089,1.102)$ & 1.34 $(1.296,1.395)$ & +0.07 $(+0.0566,+0.0767)$ \\
code & 30 & 1.06 $(1.046,1.078)$ & 1.19 $(1.135,1.279)$ & +0.04 $(+0.0261,+0.0659)$ \\
gutenberg & 30 & 1.10 $(1.086,1.110)$ & 1.40 $(1.279,1.551)$ & +0.07 $(+0.0460,+0.0984)$ \\
law & 30 & 1.10 $(1.088,1.120)$ & 1.46 $(1.352,1.580)$ & +0.07 $(+0.0513,+0.0946)$ \\
math & 30 & 1.08 $(1.066,1.103)$ & 1.23 $(1.168,1.345)$ & +0.05 $(+0.0367,+0.0699)$ \\
sep60 & 30 & 1.11 $(1.100,1.122)$ & 1.38 $(1.305,1.473)$ & +0.08 $(+0.0617,+0.0996)$ \\
\bottomrule
\end{tabular*}
\end{table}

\paragraph{Response-decay fits.}
We fit exponential and power-law response curves in log space using the
same selected lags for both fits: 9--16 and, in the separate longer-range
analysis, 9--64. We check sensitivity to response thresholds of $10^{-8}$,
$10^{-7}$, and $10^{-6}$. These finite-range fits summarize the shape of the
measured response curves, with the thresholds controlling which small
responses enter the fit. The fitted power-law slope over lags 9--64 changes
from about $-1.397$ to $-1.469$. The larger tail integral therefore
coexists with a slightly steeper fitted slope: increased persistence over
this range reflects the full response curve, including its amplitude,
rather than the slope alone. The measurements use fixed subsequent
reference tokens and compare the base model with the adapter trained
using the combined persistence, LM, and KL objective. They quantify how
this training changes predictive influence beyond the optimized lags.

For the separate analysis at two positions, the 16--32 integral ratio is
1.306 (1.247,1.377), and the 32--64 integral ratio is 1.218 (1.156,1.297).
These estimates are not pooled with the four-position analysis.
\begin{table}[htbp]
\centering\small\color{black}
\caption{\textcolor{black}{Exploratory fits of $A\exp(bh)$ and $Ah^b$ to
responses pooled across corpora, fitted in log space using the same points
with positive lags and responses above $10^{-8}$. H16 denotes measurements
through lag 16, fitted over lags 9--16; H64 denotes measurements through lag
64, fitted over lags 9--64. RMSEs measure fit error in log-response units,
not prediction error on held-out data. Results for the other response
thresholds are provided in the machine-readable report.}}
\begin{tabular*}{\linewidth}{@{\extracolsep{\fill}}lrrrrr@{}}
\toprule
Panel / variant & Lags & Exp. $b$ & Exp. RMSE & Power $b$ & Power RMSE \\
\midrule
H16/base & 8 & -0.0749 & 0.1244 & -0.9192 & 0.1230 \\
H16/0.40 & 8 & -0.0859 & 0.1112 & -1.0588 & 0.1076 \\
H64/base & 56 & -0.0433 & 0.4475 & -1.3973 & 0.3751 \\
H64/0.40 & 56 & -0.0457 & 0.4252 & -1.4690 & 0.3442 \\
\bottomrule
\end{tabular*}
\end{table}
\FloatBarrier
\endgroup

\begingroup
\color{black}
\section{Proof and Scope of Proposition~\ref{prop:persistence-repetition}}
\label{app:history-gate-proof}

\paragraph{Definitions and assumptions.}
Fix a prompt and perturbation position. Let $Z$ be the replacement token,
with $0<H(Z)<\infty$, and $Y_h$ the predictive token at lag $h$.
The token-replacement procedure defines the joint distribution
\[
    \Pr(Z=k,Y_h=v)=w_k p^{(k)}_{s,h}(v),\qquad
    \Rresp(h)=\frac{I(Z;Y_h)}{H(Z)}.
\]
The subsequent reference tokens remain fixed, as in
Appendix~\ref{app:estimator}.
Let $T\in(0,\infty]$ be the time of entry into a common repetition pattern
that generation cannot leave. Define $T$ jointly with $Z$ and $Y_h$, and assume
\begin{enumerate}
    \item $T$ is independent of the replacement token $Z$;
    \item for every lag with $\Pr(T\le h)>0$,
    $I(Z;Y_h\mid T\le h)=0$.
\end{enumerate}
The first assumption says that entry time has the same distribution for
every replacement token. The second says that, among trajectories that
have entered the pattern by lag $h$, predictions no longer distinguish
replacement choices. Predictions may still vary over time and need not
be deterministic. Both assumptions concern the same joint distribution;
a collapse time measured in a separate free-generation experiment does not
automatically satisfy them. We use continuous token time for the integrals
and allow both the full integral and expectation to be infinite.

\paragraph{Proof.}
Let $B_h=\mathbf 1_{\{T>h\}}$ and $S(h)=\Pr(T>h)$.
Adding the entry-status indicator cannot decrease mutual information.
The chain rule gives
\begin{align*}
    I(Z;Y_h)
    &\le I(Z;Y_h,B_h)\\
    &=I(Z;B_h)+S(h)I(Z;Y_h\mid B_h=1)\\
    &\hspace{2.5em}+(1-S(h))I(Z;Y_h\mid B_h=0)\\
    &\le S(h)H(Z).
\end{align*}
Indeed, the first assumption gives $I(Z;B_h)=0$ and
$H(Z\mid B_h=1)=H(Z)$ whenever $S(h)>0$.
The second assumption makes the last conditional-information term zero.
The remaining term is bounded by $H(Z\mid B_h=1)$.
Terms multiplied by zero event probabilities are omitted.
Dividing by $H(Z)>0$ yields $\Rresp(h)\le S(h)$.
By nonnegativity and the tail-integral formula,
\[
    \taumerge=\int_0^\infty\Rresp(h)\,\mathrm dh
    \le\int_0^\infty\Pr(T>h)\,\mathrm dh
    =\mathbb E[T].
\]
In particular, a divergent $\taumerge$ implies $\mathbb E[T]=\infty$.
\hfill$\square$

\paragraph{Interpretation of the bound.}
An entry time may be finite almost surely while its expectation is
infinite. For example, $\Pr(T>h)=1/(1+h)$ tends to zero but has a
divergent integral. Consequently, even a divergent persistence integral
under the proposition does not imply zero probability of eventual
repetition. Conversely, the response may decay well before entry even
when $\mathbb E[T]$ is infinite. The proposition gives a lower bound on
expected entry time; it does not guarantee that increasing a finite
$\taumerge$ increases $\mathbb E[T]$.

\paragraph{Averaging and finite-lag measurements.}
The proof above fixes the prompt and replacement position. Our reported
$\Rresp(h)$ averages local responses with entropy-weighted positions
within each prompt and equal prompt weights. If the assumptions hold
for each prompt and position, averaging the bounds with these same weights
gives a bound on the correspondingly weighted mean entry time.
No independence between different probes or between time steps is needed.

For a finite horizon $L$, the continuous formulation gives
\[
    \int_0^L\Rresp(h)\,\mathrm dh\le\mathbb E[\min(T,L)].
\]
For integer-valued token time, the exact counterpart is
\[
    \sum_{h=0}^\infty\Rresp(h)
    \le\sum_{h=0}^\infty\Pr(T>h)=\mathbb E[T].
\]
The full trapezoidal area of the sampled nonnegative response is no
larger than this sum. Our measured eight-lag area is truncated and cannot
establish convergence or divergence of the infinite integral.
Moreover, $Y_h$ is measured along a fixed reference suffix; connecting
its information to a freely generated REP-4 entry time requires the
joint assumptions above. The expectation is an arithmetic mean,
distinct from the geometric mean of horizon-capped REP-4 onsets reported in
the experiments.

\paragraph{Extension to bland continuations.}
The same bound holds for an absorbing bland continuation if its entry
time is independent of the replacement and predictions after entry no
longer distinguish that replacement. Bland text retaining historical
details, or different loops preserving replacement identities, need not
meet these assumptions.
\endgroup

\section{Extended Related Work}
\label{app:related}

\subsection{Mode Collapse and Text Degeneration}

Mode collapse is a distribution-level failure: a generator covers too narrow a
range of outcomes even when individual samples appear plausible. The problem is
most familiar from generative adversarial networks, where training methods aim
to prevent different inputs from producing the same few outputs
\citep{goodfellow2014generative,salimans2016improved,metz2017unrolled}.
Precision--recall evaluations likewise separate sample quality from coverage of
the data distribution \citep{sajjadi2018assessing}. We use the same broad idea
of diversity loss, but study trajectories that unfold over time rather than a
set of independent samples.

The corresponding literature in language modeling studies \emph{neural text
degeneration}. Greedy and beam decoding can produce repetitive text even when a
model assigns high likelihood to natural-language data
\citep{holtzman2020curious}. Degeneration includes exact token loops, repeated
syntactic templates, and restatements that make no semantic progress
\citep{dong2025repetition,du2026geometric}. These failures are usually measured
through output quality, repetition frequency, or the presence of a loop. Our
work instead asks how the diversity of the trajectory ensemble changes before a
persistent loop appears.

Existing explanations identify several mechanisms behind repetition.
\citet{fu2021theoretical} derive a ``high-inflow'' effect in a Markov generation
model: many tokens can point with high probability to the same next token,
making a return more likely. Other accounts emphasize self-reinforcement after
a string has begun to repeat \citep{xu2022breakloop} or repeated material in the
training corpus \citep{li2023repetition}. These mechanisms explain why a loop
forms or becomes difficult to leave. We ask a complementary quantitative
question: how do prompt-based measurements predict the typical time to
persistent repetition across a set of rollouts?

\subsection{Long-Horizon Autoregressive Generation}

Long-horizon generation has received growing attention as language models are
used for long-form writing, extended reasoning, and multi-step tasks
\citep{pham2024suri,bai2025longwriter,yao2023react}. Long-context understanding
and long-form generation are distinct abilities. A model may retrieve
information from a long input yet fail to produce a comparably long and coherent
document. LongWriter reports that models with context windows beyond
100,000 tokens often stop after about 2,000 generated words
\citep{bai2025longwriter}. Long generation poses a separate challenge because
every generated token becomes part of the context for all later predictions.

Repeated conditioning on model outputs creates failures that context length and
next-token loss alone do not fully characterize. Models with similar predictive loss can behave
differently once decoding begins \citep{liu2023same,wiher2022decoding}.
Exposure-bias research studies the shift from natural-language histories during
training to model-generated histories at inference time
\citep{chiang2021degeneration,arora2022exposure}. Early deviations can compound,
but models can also recover rather than accumulate errors monotonically
\citep{he2021selfrecovery}. Over longer outputs, generation may become
repetitive, converge to a fixed template, stop early, or remain locally fluent
while losing global structure \citep{deng2022model}. Factual errors can also
snowball \citep{zhang2024snowball}, and factual precision often declines with
response length \citep{zhao2025length}. These studies show how model-generated
histories affect output quality. We focus on predicting the onset of persistent
repetition, rather than treating it as a measure of every form of degeneration.

One line of work targets degeneration directly through training or decoding.
Training methods use unlikelihood objectives or synthetic repetition data
\citep{welleck2020unlikelihood,xu2022breakloop}. Decoding methods use probability
truncation \citep{fan2018hierarchical,holtzman2020curious,
finlayson2024closing}, repetition penalties
\citep{keskar2019ctrl,zhu2023penalty}, locally typical sampling
\citep{meister2023locally}, contrastive decoding \citep{li2023contrastive}, or
comparisons with earlier predictive distributions \citep{xu2023lookback}.
Specialized methods target structural repetition in code
\citep{dong2025repetition} or regulate the value cache during generation
\citep{du2026geometric}.

Another line of work improves long-form output by adding data or structure.
Long-output supervised fine-tuning and preference learning teach models to
produce longer responses \citep{pham2024suri,bai2025longwriter,ping2025longdpo}.
Planning methods use coarse-to-fine representations, content plans, or detailed
outlines \citep{tan2021progressive,hu2022planet,yang2023doc}. Other systems
decompose a long task or add reasoning, tools, feedback, branching, and
backtracking \citep{bai2025longwriter,yao2023react,yao2023tree}. These methods
change training, decoding, or trajectory structure to improve the generated
output. Our goal is complementary: to relate drifting and merging to collapse time
under uninterrupted generation with a fixed decoding rule. The joint predictor
uses prompt-based measurements to predict mean log collapse time across rollouts.

\begin{table}[t]
\vskip-1em
\caption{Related measures of dependence and information persistence.
Rows summarize the cited formulations, not limits on their possible extensions.
$\taumerge$ combines model-supported token replacements, a predictive-distribution
readout, and a finite-lag integral. MI denotes mutual information; JSD denotes
Jensen--Shannon divergence; KL denotes Kullback--Leibler divergence.}
\vskip 0.5em
\label{tab:related-timescales}
\centering
\footnotesize
\setlength{\tabcolsep}{2.5pt}
\renewcommand{\arraystretch}{1.12}
\begin{tabular*}{\linewidth}{@{\extracolsep{\fill}}
                >{\raggedright\arraybackslash}p{0.25\linewidth}
                >{\raggedright\arraybackslash}p{0.18\linewidth}
                >{\raggedright\arraybackslash}p{0.20\linewidth}
                >{\raggedright\arraybackslash}p{0.16\linewidth}
                >{\raggedright\arraybackslash}p{0.16\linewidth}@{}}
\toprule
Measure & Variation & Readout & Statistic & Lag summary \\
\midrule
\multicolumn{5}{@{}l}{\textit{Observational dependence}} \\
\addlinespace[1pt]
Lagged token MI \citep{lin2017critical}
    & Observed sequence & Token pair & MI & Lag curve \\
Neural information timescale \citep{rudelt2021embedding}
    & Observed history & Past and current spiking & MI & Timescale \\
Integrated autocorrelation \citep{sokal1997monte}
    & Observed trajectory & Scalar observable & Correlation & Integrated time \\
\midrule
\multicolumn{5}{@{}l}{\textit{Perturbation-based measures}} \\
\addlinespace[1pt]
Context ablation \citep{khandelwal2018sharp}
    & Remove/shuffle context & Next-token loss & Cross-entropy & Loss vs. context range \\
Fisher memory \citep{ganguli2008memory}
    & Infinitesimal input change & State distribution & Fisher information & Curve and total capacity \\
Information response \citep{auconi2021response}
    & Infinitesimal state change & Later state distribution & KL ratio & Response curve \\
$\taumerge$ (ours)
    & Model-supported token replacement & Predictive distribution & Entropy-normalized MI & Finite-lag integral \\
\bottomrule
\end{tabular*}
\end{table}

\subsection{Language Complexity and Autoregressive Dynamics}

Natural language has statistical structure far beyond the next token. Entropy
rate measures its irreducible uncertainty \citep{shannon1951prediction}, while
scaling relations describe vocabulary growth, fluctuations, and long-range
dependence across text. These scaling properties have been used to evaluate
whether language models reproduce the global structure of natural language
\citep{takahashi2019evaluating}. More recently, repeated-subsequence statistics
have revealed systematic differences between the long-range organization of
natural-language and LLM-generated texts, even when both are locally fluent
\citep{tanakaishii2026repeated}. \citet{du2024manifold} estimate the correlation
dimension of natural language on a statistical manifold.

Generation-time studies ask how this structure changes when a model repeatedly
conditions on its own outputs. Studies of sampling temperature examine
repetitive and incoherent regimes
\citep{basu2021mirostat,nakaishi2024phase}. Correlation-dimension analyses measure
long-range structure in autoregressive trajectories and link collapsed outputs
to lower dimension and persistent directions in the value cache
\citep{du2025correlation,du2026geometric}. These studies provide dynamical
descriptions of degeneration and motivate
our focus on drifting and merging. We test whether measurements of these two
processes on prompts jointly predict collapse time.

Scaling laws offer a complementary way to relate models, data, and training.
Next-token predictive loss follows simple relations with model size, data,
and compute \citep{kaplan2020scaling,henighan2020scaling,hoffmann2022training}.
Related work uses observational scaling relations to predict broader model
performance \citep{ruan2024observational}. These laws mainly concern prediction
loss or task performance. Our joint predictor instead combines drifting and
merging to predict repetitive collapse time.

Several existing measures quantify how dependence or information persists over
time. Lagged token mutual information, neural information timescales, and
integrated autocorrelation are observational
\citep{lin2017critical,rudelt2021embedding,sokal1997monte}. Perturbation-based
alternatives include context ablation, Fisher memory, and information response
\citep{khandelwal2018sharp,ganguli2008memory,auconi2021response}. Our merging
measurement changes one model-supported token, holds the intervening text fixed,
and reads the complete later predictive distribution.
Section~\ref{sec:taupert-definition} and
Table~\ref{tab:related-timescales} give the detailed design.

Table~\ref{tab:related-timescales} distinguishes these measures by their
perturbations, readouts, and summaries over time. Observational measures capture
dependence in recorded sequences, rather than the response to a controlled token
change; autocorrelation further depends on the chosen scalar observable.
Context ablation measures how removing or shuffling context changes
next-token loss. Fisher memory measures the sensitivity of a noisy system's
state distribution to infinitesimal changes in past inputs; its memory curve
also yields an integrated capacity. Information response normalizes the KL
change in a later state distribution by the KL cost of the perturbation in the
small-perturbation limit. Its fluctuation-response formulation can also express
this response through unperturbed statistics under the stated assumptions.
Thus, perturbation-based definitions need not require experimental interventions.

Different from the perturbation-based approach of Fisher memory and information
response \citep{ganguli2008memory,auconi2021response}, our method uses finite
token replacements and later predictive distributions rather than infinitesimal
changes in a continuous state or input. Relative to context ablation
\citep{khandelwal2018sharp}, we examine how predictive differences persist over
time rather than how removing context changes prediction loss. We connect this
persistence to drifting to predict repetitive collapse time and test
persistence-targeted fine-tuning.

\section{Extended Discussion and Limitations}
\label{sec:discussion}

\paragraph{Beyond repetitive collapse.}

The examples in Appendix~\ref{app:qualitative-regimes} help distinguish
repetition from other forms of degeneration. Table~\ref{tab:qualitative-regimes}
shows that the selected bland condition has longer $\taudrift$ and shorter
$\taumerge$ than the base-model incoherent condition. This is consistent with
retaining language structure while losing context-dependent variation.
The overly strong fine-tuning update shows the opposite risk: longer
$\taumerge$ can accompany a breakdown of word and sentence structure. These
selected examples support the qualitative interpretation of drifting and
merging, but do not establish onset criteria for blandness or incoherence.

\paragraph{Implications for long-horizon generation.}

The attention-temperature and post-training results show that prompt loss
alone does not account for variation in collapse time. Measuring drifting
and merging during free generation could test whether their changes precede
repetition and whether their relative importance changes as context grows.

\paragraph{Limitations and scope.}

The current persistence measure does not distinguish useful context from
irrelevant token differences. Studying which differences are retained is
therefore important when using persistence as a training objective.
The quantitative analysis also focuses on uninterrupted greedy generation.
Sampling, instruction-guided generation, and interactive feedback can change
both processes; applying the framework to these settings requires testing
the relation again rather than assuming the fitted coefficients remain valid.

\end{document}